\PassOptionsToPackage{table,dvipsnames}{xcolor}
\PassOptionsToPackage{shortlabels,inline}{enumitem}
\PassOptionsToPackage{hyphens}{url}
\documentclass{perceptron}
\makeatletter
\ifPDFTeX\else\@namedef{ver@fontenc.sty}{}\@namedef{opt@fontenc.sty}{T1}\fi
\makeatother
\usepackage[font=footnotesize,skip=3pt,subrefformat=parens]{subcaption}
\usepackage{environ}
\newif\ifarxiv\arxivtrue
\expandafter\ifx\csname ifarxiv\endcsname\relax\expandafter\newif\csname ifarxiv\endcsname\fi
\newif\ifabstractlinks\abstractlinkstrue
\usepackage[T1]{fontenc}
\usepackage{microtype}
\usepackage{multirow}
\usepackage{array}
\usepackage{pifont}
\usepackage{enumitem}
\usepackage{booktabs}
\usepackage{tikz}
\usepackage{cuted}
\usepackage{pgfplots}
\pgfplotsset{compat=1.17}

\usetikzlibrary{patterns}
\newcommand{\dataset}{EgoHome\xspace}
\newcommand{\psd}{\operatorname{PSD}}
\newcommand{\chf}{\operatorname{CHF}}

\newcommand{\missing}[1]{\par\smallskip\noindent\fbox{\parbox{0.94\linewidth}{\footnotesize\textbf{Draft placeholder.} #1}}\par\smallskip}

\newcommand{\na}{\textemdash}
\renewcommand{\missing}[1]{\textbf{ARXIV-TODO: draft placeholder}}

\newif\ifshowedits
\showeditstrue              %
\showeditsfalse %

\ifshowedits
  \usepackage[draft,authormarkup=none,defaultcolor=RoyalBlue]{changes}
\else
  \usepackage[final,authormarkup=none,defaultcolor=RoyalBlue]{changes}
\fi
\definechangesauthor[name={Gagan},color=RoyalBlue]{GG}
\setcommentmarkup{\textcolor{BrickRed}{\textbf{[Comment:} #1\textbf{]}}}

\usepackage{adjustbox}
\newenvironment{fitwidth}{\adjustbox{max width=\textwidth}\bgroup}{\egroup}
\newcommand{\colfit}[1]{\adjustbox{max width=\columnwidth}{#1}}
\abstractlinksfalse %
\crefname{section}{Sec.}{Secs.}
\Crefname{section}{Section}{Sections}
\crefname{table}{Tab.}{Tabs.}
\Crefname{table}{Table}{Tables}

\title{EgoHome: Benchmarking Fine-Grained Egocentric Annotations across Temporal Granularities}
\author{%
Jeremy Dohmann \And Pooja Sethi \And Gagan Mundada \And Subraiz Ahmed \AND
Davit Shadunts \And Patrick Huber \And Cedric Ith \And Eric Pence \AND
Aanika Atluri \And Greg Priessnitz \And Hongyuan Zhan \And Philipp Guevorguian \AND
Denis Savenkov \And Akshat Shrivastava \And Armen Aghajanyan}
\RenewEnviron{abstract}{\global\let\egoabstract\BODY}
\begin{abstract}
Egocentric video is a promising scalable data source for robot learning, but training world and vision-language-action (VLA) models on it often requires fine-grained annotations of activities and hand interactions. Such annotations are increasingly generated by vision-language models (VLMs) or compound AI systems, yet their quality is hard to assess: existing benchmarks evaluate subtask segmentation, hand localization, and per-hand action captioning separately, never jointly on the same videos.
We introduce \dataset, a benchmark of 137 household egocentric clips ($\sim$2 hours) with four synchronized annotation types: subtask segments, hand boxes, per-hand actions, and per-hand captions, totaling over 400K boxes and 12K temporal segments, 3,351 of them shorter than one second. We also propose permissible subsegment Dice (PSD), a metric that tolerates differences in annotation granularity through many-to-many segment matching.
We benchmark ten configurations spanning frontier VLMs, agentic annotation harnesses, and a specialist pipeline. Across them, eight exceed the whole-clip reference-label oracle on subtasks. Among the nine configurations producing hand-action and caption annotations, two exceed the hand-action oracle and all nine exceed the hand-caption oracle. Agreement is lower within brief reference intervals. For GPT-6 Astra at 4\,fps, hand-caption PSD decreases from 0.830 for reference segments lasting at least one second to 0.560 for those shorter than half a second.\ifabstractlinks\par\vspace{-\parskip}{\raggedright\small Dataset: \url{https://huggingface.co/datasets/PerceptronAI/EgoHome}\\
Code: \url{https://github.com/perceptron-ai-inc/egohome_public_release}\par}\fi

\end{abstract}
\makeatletter\def\pc@abstract{\egoabstract}\makeatother %
\data{https://huggingface.co/datasets/PerceptronAI/EgoHome}
\code{https://github.com/perceptron-ai-inc/egohome_public_release}

\begin{document}
\raggedbottom
\maketitle
\section{Introduction}
\label{sec:intro}

\newcommand{\introheading}[1]{\ifshowedits\par\smallskip\noindent{\color{red}\bfseries #1}\par\nobreak\fi}

Robot learning is limited by the scarcity of diverse interaction data. Collecting demonstrations on physical robots requires human effort, hardware, and repeated trials across tasks and environments~\cite{kareer2024egomimic}. Human egocentric video records people performing tasks from a first-person perspective and can broaden the data available for robot learning~\cite{kareer2024egomimic,zheng2026egoscale}.

Task and hand-action annotations provide supervision for learning from egocentric video. They describe how a manipulation task is carried out, including each hand's role and how the two hands coordinate~\cite{shen2026egoactionbench}. Generating these annotations at scale requires models that follow rapid movements, detect short interactions, and interpret actions in the context of the surrounding activity~\cite{perrett2025hdepic,shen2026egoactionbench}. Recognizing a task such as opening a jar does not establish whether a model can identify each hand's role.

Evaluating egocentric annotations requires assessing what task is being performed, where each hand is, and what each hand does over time. Existing benchmarks evaluate these capabilities separately. Ego4D and HD-EPIC provide hand and action annotations, but evaluate understanding through recognition, localization, or question answering rather than through generated temporal annotations~\cite{grauman2022ego4d,perrett2025hdepic}. WGO-Bench evaluates subtask segmentation and description without hand-level outputs~\cite{macrodata2026}. EgoActionBench evaluates captions of brief actions on separate hand timelines, but does not include task-level subtasks, hand localization, or categorical action labels~\cite{shen2026egoactionbench}. These benchmarks measure different capabilities on different videos, leaving open whether a model that correctly describes the overall task can also identify what each hand is doing. No existing benchmark jointly evaluates subtask descriptions, hand localization, categorical hand actions, and free-form hand captions on the same videos.

We introduce \dataset, a benchmark that evaluates all four annotation types on the same videos.{} Its human-reviewed annotations include 12,233 temporal segments across three annotation types and over 400,000 left/right hand bounding boxes, covering approximately two hours of egocentric footage from 137 household clips. The temporal layers contain subtask descriptions, categorical hand actions, and free-form hand captions. Separate hand timelines preserve each hand's role and temporal boundaries during interactions. Across the three temporal layers, 3,351 segments last less than one second, allowing evaluation of brief interactions within broader activities. Aggregate scores differ across annotation tasks on the same videos, and agreement is lower within brief reference intervals.

Evaluating these fine-grained temporal annotations requires distinguishing annotation errors from differences in temporal segmentation. We introduce permissible subsegment Dice (PSD), which uses many-to-many matching to credit compatible descriptions at different temporal granularities. Unsupported predictions and uncovered reference intervals reduce the score. We apply PSD to subtask descriptions, hand-action labels, and hand captions.

Our contributions are:
\begin{enumerate}[label=\arabic*.,leftmargin=*,nosep]
\item We introduce \dataset, a densely annotated, human-reviewed benchmark combining subtask descriptions, hand localization, and independent action and caption timelines for the left and right hands on the same egocentric videos.
\item We propose PSD, a temporal evaluation metric that uses many-to-many matching to accommodate compatible descriptions at different levels of temporal granularity.
\item We benchmark contemporary annotation systems across all four tasks and characterize temporal agreement by reference-segment duration.
\end{enumerate}
\section{Related Work}
\label{sec:related}

\paragraph{Egocentric supervision and robot learning}
EPIC-KITCHENS-100 provides temporally annotated everyday actions. Ego4D and Ego-Exo4D cover a range of human activities, interactions, and camera perspectives~\cite{damen2022epic100,grauman2022ego4d,grauman2024egoexo4d}. VISOR provides hand and object masks with contact relations~\cite{darkhalil2022visor}. HOI4D combines hand and object geometry with action segmentation, and HD-EPIC relates detailed action descriptions to recipe steps, hand masks, object motion, and scene geometry~\cite{liu2022hoi4d,perrett2025hdepic}. EgoMimic learns from both human and robot demonstrations, while Phantom converts human demonstrations into pairs of observations and actions for robots~\cite{kareer2024egomimic,lepert2025phantom}. EgoHome evaluates hand localization, task descriptions, categorical hand actions, and hand captions extracted from the same human video clips.

\paragraph{Temporal annotation and individual hand activity}
Dense video captioning involves identifying when events occur and describing them. Vid2Seq jointly predicts event timestamps and descriptions~\cite{yang2023vid2seq}. WGO-Bench evaluates subtask boundaries, descriptions, and end-to-end annotations across human and robot recordings~\cite{macrodata2026}. EgoActionBench provides hand-activity captions on separate Left, Right, and Both tracks~\cite{shen2026egoactionbench}. EgoHome separately evaluates categorical action labels and free-form captions for each hand, alongside subtask descriptions and spatial hand localization. We also report temporal scores by reference-segment duration.

\paragraph{Temporal correspondence and semantic evaluation}
Evaluation depends on how predicted and ground truth segments are aligned. WGO-Bench's end-to-end score combines thresholded temporal overlap with semantic label agreement, while SODA uses ordered matching to evaluate event descriptions~\cite{macrodata2026,fujita2020soda}. SodaM handles ambiguous scene boundaries through many-to-one merging. EgoActionBench uses content agreement to select a prediction for each reference action, then measures semantic and temporal quality. It also reports a separate one-to-one F1 component~\cite{yao2026timechat,shen2026egoactionbench}. PSD allows multiple matches between temporally overlapping segments with compatible labels. It accounts for different ways of dividing an activity and penalizes incorrect predictions and missed intervals. Matches for hand-specific annotations must refer to the same hand.
\section{The EgoHome Dataset}
\label{sec:dataset}

\begin{figure*}[t]
\centering
\includegraphics[width=\textwidth]{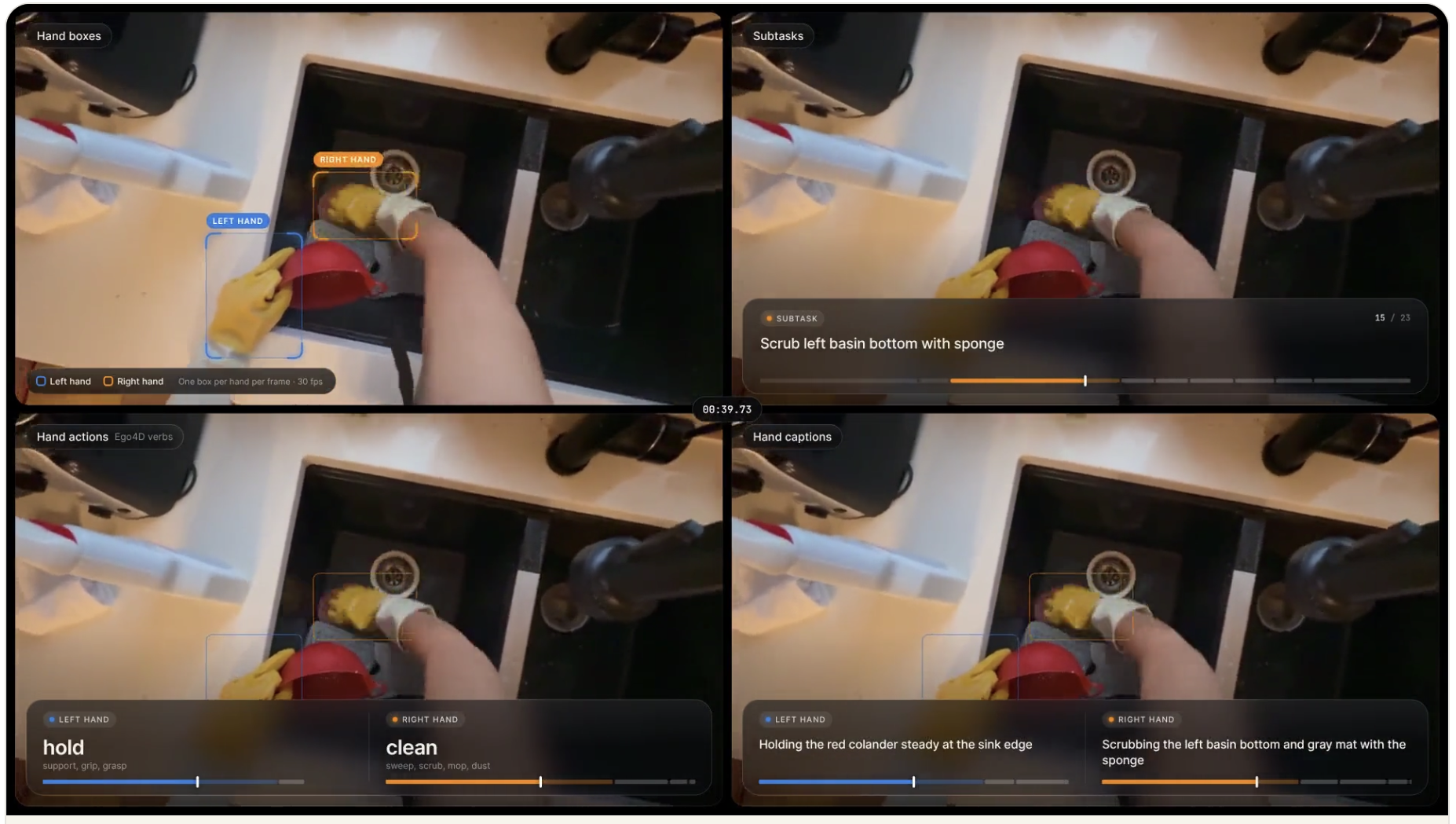}
\caption{\textbf{Four synchronized annotation types.} The panels show the same frame from a sink-cleaning clip in \dataset with hand boxes (top left), the current subtask (top right), categorical hand actions (bottom left), and free-form hand captions (bottom right). Actions and captions describe each hand separately: here the left hand holds the red colander steady at the sink edge (\emph{hold}) while the right hand scrubs the basin with a sponge (\emph{clean}).}
\label{fig:overview}
\end{figure*}

\dataset is an evaluation benchmark of 137 egocentric household-manipulation clips drawn from 46 source videos, totaling approximately two hours. Each clip has four synchronized annotation types: hand bounding boxes, open-vocabulary subtask descriptions, categorical hand actions, and free-form hand captions (\cref{fig:overview}). The action and caption timelines have separately defined boundaries for each hand and annotation type.

\subsection{Data sources and clip selection}

Source footage was collected by an external data collection provider using head-mounted cameras. The provider recruited the camera wearers, obtained their informed consent to be recorded and for the footage to be used and redistributed for research, and licensed the recordings to us. No institutional review board reviewed this work because the authors had no contact with participants and received only the licensed recordings. Activities include washing dishes, cleaning microwaves and stovetops, and folding laundry. Videos are released as clips of up to 60 seconds, at a resolution of $1920 \times 1080$ pixels and a frame rate of 30\,fps. For each clip, the release records the source-video identifier and starting offset within the original recording.\ The dataset is available at \url{https://huggingface.co/datasets/PerceptronAI/EgoHome} under the CC BY-NC 4.0 license, and the evaluation code at \url{https://github.com/perceptron-ai-inc/egohome_public_release} under the MIT license.

\subsection{Annotation definitions}\label{sec:annotations}

Hand boxes locate the left and right hands in individual frames. Subtasks, hand actions, and hand captions describe temporal intervals, with start and end times measured in seconds from the beginning of the clip.

\paragraph{Subtask descriptions} Each subtask segment summarizes the person's activity over a temporal interval, such as ``scrubbing the stovetop.'' It contains a start time, an end time, and an open-vocabulary description of the task-level activity.

\paragraph{Hand bounding boxes} Each annotated frame has a timestamp and a separate box for each visible hand, labeled left or right and expressed as $(x_{\min}, y_{\min}, x_{\max}, y_{\max})$. Coordinates are normalized to the range $[0,1000]$ using the image width and height for the respective axes. An off-screen hand has a null entry. Box trajectories are released at 30\,fps.

\paragraph{Categorical hand actions} Hand actions assign a verb label to each temporal segment on separate left- and right-hand tracks. Labels come from a 118-class verb vocabulary derived from Ego4D FHO~\cite{grauman2022ego4d}, including actions such as \emph{hold}, \emph{take}, and \emph{fold}. Each hand has its own sequence of intervals, allowing simultaneous actions to have different labels and temporal boundaries.

\begin{table*}[t]
\centering
\small
\caption{\textbf{Comparison of annotation coverage.}
Spatial annotations include hand boxes, masks, or 3D pose. Categorical hand actions denote a dedicated closed-vocabulary verb timeline for each hand. Hand captions denote independently segmented hand-specific descriptions. A dash indicates that the specified annotation layer is not provided in the listed release.}
\label{tab:dataset_comparison_sec3}
\setlength{\tabcolsep}{8pt}
\renewcommand{\arraystretch}{1.15}
\begin{tabular}{@{}lcccc@{}}
\toprule
Dataset &
  \shortstack{Subtask\\description layer} &
  \shortstack{Hand spatial\\annotations} &
  \shortstack{Categorical\\hand-action layer} &
  \shortstack{Independent\\hand-caption timelines} \\
  \midrule
  VISOR\textsuperscript{a}~\cite{darkhalil2022visor}
      & -- & $\checkmark$ & -- & -- \\
  HoloAssist~\cite{wang2023holoassist}
      & $\checkmark$ & $\checkmark$ & -- & -- \\
  HD-EPIC\textsuperscript{b}~\cite{perrett2025hdepic}
      & $\checkmark$ & $\checkmark$ & -- & -- \\
  WGO-Bench~\cite{macrodata2026}
      & $\checkmark$ & -- & -- & -- \\
  EgoActionBench\textsuperscript{c}~\cite{shen2026egoactionbench}
      & -- & -- & -- & $\checkmark$ \\
\midrule
\textbf{\dataset}
      & $\checkmark$ & $\checkmark$ & $\checkmark$ & $\checkmark$ \\
\bottomrule
\end{tabular}
\smallskip
\begin{minipage}{\textwidth}
\footnotesize
\textsuperscript{a}VISOR adds spatial annotations to an EPIC-KITCHENS subset. It inherits action labels and narrations, but does not provide a separate subtask-description layer. \textsuperscript{b}HD-EPIC provides action categories, detailed narrations, and parsed hand identities on event intervals; these are not independently segmented left/right action and caption timelines. \textsuperscript{c}EgoActionBench provides Left, Right, and Both caption tracks with structured verb and motion facets. These facets accompany caption intervals rather than forming a separate closed-vocabulary hand-action timeline.
\end{minipage}
\end{table*}

\paragraph{Hand captions} Hand captions provide free-form descriptions on separate left- and right-hand timelines. A caption can identify the object involved and describe the interaction, as in ``holding white container steady.'' Each caption has its own start and end time. The released caption and categorical-action timelines can have different boundaries.

\subsection{Annotation pipeline and quality control} We initialize all four annotation types with synthetic labels, which a team of five human annotators then corrects. A member of the research team manually reviews every clip after correction.

We select annotators in two calibration stages. Candidates first annotate a clip labeled by a research-team member. They receive feedback on incorrect annotations and may reattempt the calibration up to three times, without seeing the reference annotations. In a second calibration over ten clips, we compare agreement among annotators with their agreement against the initial labels. We selected five annotators from 50 candidates.

We generate synthetic hand-box annotations at 8 fps. Human annotators verify and correct hand boxes at 10 fps, and a temporal smoothing procedure produces the released 30 fps trajectories.

Annotation across all four layers requires an average of 115.9 minutes of active work per minute of video. On a one-hour subset annotated independently by two annotators, mean inter-annotator agreement (IAA) is 0.871 for subtask descriptions, 0.990 for hand boxes, 0.793 for hand captions, and 0.785 for categorical hand actions. These mean agreement scores exceed the highest scores among the evaluated systems on all four tasks (Figure~\ref{fig:egohome_iaa_four_panel}).
\begin{table}[h]
  \centering\small
  \caption{Hand-specific temporal statistics computed from full-precision segment boundaries. Counts use strict duration thresholds.}
  \label{tab:hand_temporal_stats}
  \begin{tabular}{@{}lrr@{}}
  \toprule
  Hand actions & Left & Right \\
  \midrule
  Segments per clip & 17.3 & 19.4 \\
  Median duration (s) & 1.45 & 1.34 \\
  Mean duration (s) & 2.49 & 2.39 \\
  Segments $<0.5$\,s & 162 & 240 \\
  Segments $<1$\,s & 726 & 929 \\
  \midrule
  Hand captions & Left & Right \\
  \midrule
  Segments per clip & 18.4 & 20.1 \\
  Median duration (s) & 1.55 & 1.49 \\
  Mean duration (s) & 2.50 & 2.38 \\
  Segments $<0.5$\,s & 144 & 176 \\
  Segments $<1$\,s & 706 & 842 \\
  \bottomrule
  \end{tabular}
  \end{table}

\subsection{Dataset statistics and comparison}

\dataset contains 417,912 hand boxes at 214,084 annotated frame timestamps, with boxes for both hands at 95.2\% of these timestamps. The temporal annotations comprise 1,924 subtask segments, 5,032 hand-action segments, and 5,277 hand-caption segments, totaling 12,233 segments across the three layers. Hand-action and caption counts include annotations for both hands. Compared with WGO-Bench (71.5\,min and 743 subtask segments)~\cite{macrodata2026}, \dataset has 1.7$\times$ as much video and 2.6$\times$ as many subtask segments. Its subtasks are shorter on average (3.57\,s versus 5.77\,s), and it includes 10,309 additional per-hand segments.

The hand-specific annotations capture shorter events than the subtask layer. Subtasks have a median duration of 2.50\,s (full distribution in the supplementary material), compared with approximately 1.40\,s for hand actions and 1.50\,s for hand captions (Table~\ref{tab:hand_temporal_stats}). Across the temporal layers, 3,351 segments (27.4\%) last less than one second, and 752 (6.1\%) last less than half a second. The shortest labeled interval lasts 100\,ms. Of the sub-half-second segments, 30 are subtasks, 402 are hand actions, and 320 are hand captions.

 \dataset uses an Ego4D-derived vocabulary of 118 action labels, of which 47 appear in the released annotations. The most frequent are \emph{hold}, \emph{take}, and \emph{put}, with 802, 615, and 595 segments, respectively. Hand captions contain 3,914 unique caption strings. Across the released video duration, the left and right hands have identical categorical action labels for 42.4\% of the time and exactly matching caption strings for 29.2\%.

Table~\ref{tab:dataset_comparison_sec3} compares annotation coverage with related datasets and benchmarks. HD-EPIC~\cite{perrett2025hdepic} combines recipe steps, action categories, detailed narrations, and hand masks, with hand identities attached to narrated events. EgoActionBench~\cite{shen2026egoactionbench} provides temporally localized captions on Left, Right, and Both tracks, together with structured verb and motion facets. \dataset combines subtask descriptions and hand localization with independently segmented categorical-action and caption timelines for each hand. All four annotation types are available on every clip, enabling evaluation of all four tasks on the same footage.

\begin{table}[t]
\centering
\small
\renewcommand{\arraystretch}{1.1}
\caption{Notation used in the evaluation metrics.}
\label{tab:notation}
\begin{tabular}{@{}p{0.25\columnwidth}p{0.69\columnwidth}@{}}
\toprule
Symbol & Meaning \\
\midrule
$P$, $R$ & Predicted and reference segment sets \\
$s$, $S$ & A temporal segment and a set of segments \\
$I(s)$ & Time interval of segment $s$ \\
$|I(s)|$ & Duration of segment $s$ \\
$J(s,s')$ & Binary compatibility judgment between segments \\
$m(s,S)$ & Duration of $s$ covered by compatible segments in $S$ \\
$\mathrm{PSD}(P,R)$ & Permissible subsegment Dice score \\
$F_p$, $F_r$ & Evaluated frame indices with predicted and reference boxes for one hand \\
$T_r$ & Frames from a hand's first to its last reference box \\
$z_i$ & Indicator that both boxes exist and the predicted centroid lies inside the reference box \\
$\chf$ & Centroid hit fraction \\
\bottomrule
\end{tabular}
\end{table}

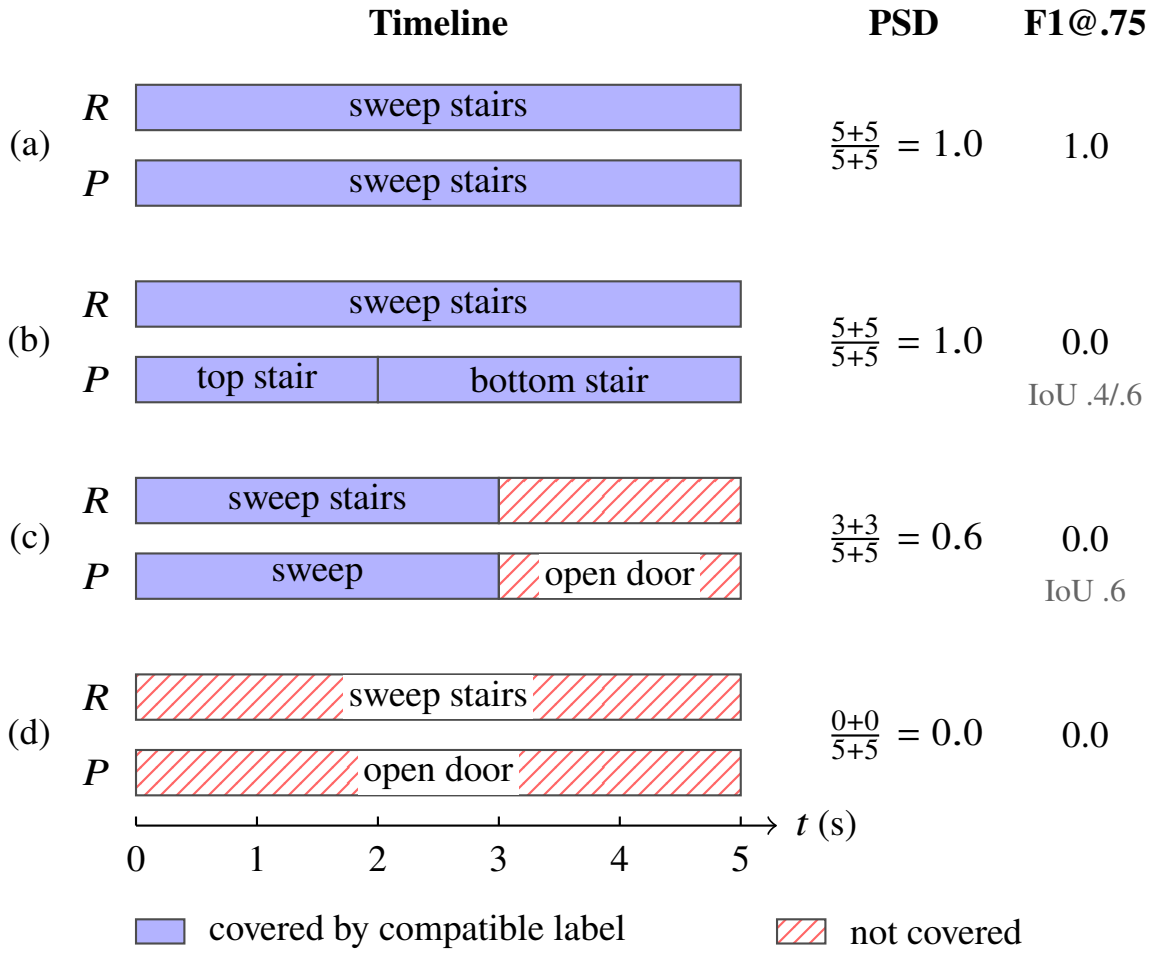
\begin{figure}[t]
\centering
\begin{tikzpicture}[
    x=0.80cm, y=1cm, font=\scriptsize,
    cov/.style={draw=black!70, fill=blue!30},            %
    unc/.style={draw=black!70, pattern=north east lines,
                pattern color=red!60},                     %
    lab/.style={anchor=center, inner sep=0pt},
  ]
  \def\h{0.30}  %
  \node[anchor=south] at (2.5,0.35) {\textbf{Timeline}};
  \node[anchor=south] at (6.35,0.35) {\textbf{PSD}};
  \node[anchor=south] at (7.85,0.35) {\textbf{F1@.75}};
  \newcommand{\rowlabels}[2]{%
    \node[anchor=east] at (-0.55,#1-0.25) {#2};
    \node[anchor=east] at (-0.05,#1) {$R$};
    \node[anchor=east] at (-0.05,#1-0.5) {$P$};
  }
  \rowlabels{0}{(a)}
  \draw[cov] (0,-\h/2) rectangle (5,\h/2);   \node[lab] at (2.5,0) {sweep stairs};
  \draw[cov] (0,-0.5-\h/2) rectangle (5,-0.5+\h/2); \node[lab] at (2.5,-0.5) {sweep stairs};
  \node at (6.35,-0.25) {$\frac{5+5}{5+5}=1.0$};
  \node at (7.85,-0.25) {1.0};
  \def\yy{-1.3}
  \rowlabels{\yy}{(b)}
  \draw[cov] (0,\yy-\h/2) rectangle (5,\yy+\h/2); \node[lab] at (2.5,\yy) {sweep stairs};
  \draw[cov] (0,\yy-0.5-\h/2) rectangle (2,\yy-0.5+\h/2); \node[lab] at (1,\yy-0.5) {top stair};
  \draw[cov] (2,\yy-0.5-\h/2) rectangle (5,\yy-0.5+\h/2); \node[lab] at (3.5,\yy-0.5) {bottom stair};
  \node at (6.35,\yy-0.25) {$\frac{5+5}{5+5}=1.0$};
  \node at (7.85,\yy-0.25) {0.0};
  \node[font=\tiny, text=black!60, anchor=north] at (7.85,\yy-0.4) {IoU .4/.6};
  \def\yy{-2.6}
  \rowlabels{\yy}{(c)}
  \draw[cov] (0,\yy-\h/2) rectangle (3,\yy+\h/2);
  \draw[unc] (3,\yy-\h/2) rectangle (5,\yy+\h/2);  \node[lab] at (1.5,\yy) {sweep stairs};
  \draw[cov] (0,\yy-0.5-\h/2) rectangle (3,\yy-0.5+\h/2); \node[lab] at (1.5,\yy-0.5) {sweep};
  \draw[unc] (3,\yy-0.5-\h/2) rectangle (5,\yy-0.5+\h/2); \node[lab,fill=white,inner sep=1pt] at (4,\yy-0.5) {open door};
  \node at (6.35,\yy-0.25) {$\frac{3+3}{5+5}=0.6$};
  \node at (7.85,\yy-0.25) {0.0};
  \node[font=\tiny, text=black!60, anchor=north] at (7.85,\yy-0.4) {IoU .6};
  \def\yy{-3.9}
  \rowlabels{\yy}{(d)}
  \draw[unc] (0,\yy-\h/2) rectangle (5,\yy+\h/2); \node[lab,fill=white,inner sep=1pt] at (2.5,\yy) {sweep stairs};
  \draw[unc] (0,\yy-0.5-\h/2) rectangle (5,\yy-0.5+\h/2); \node[lab,fill=white,inner sep=1pt] at (2.5,\yy-0.5) {open door};
  \node at (6.35,\yy-0.25) {$\frac{0+0}{5+5}=0.0$};
  \node at (7.85,\yy-0.25) {0.0};
  \def\ya{-4.75}
  \draw[->] (0,\ya) -- (5.3,\ya) node[right] {$t$\,(s)};
  \foreach \t in {0,...,5} \draw (\t,\ya) -- ++(0,0.06) node[below=2pt] {\t};
  \def\yl{-5.45}
  \draw[cov] (0,\yl-0.08) rectangle (0.4,\yl+0.08); \node[anchor=west] at (0.45,\yl) {covered by compatible label};
  \draw[unc] (5.3,\yl-0.08) rectangle (5.7,\yl+0.08); \node[anchor=west] at (5.75,\yl) {not covered};
\end{tikzpicture}
\caption{\textbf{PSD and semantic F1@0.75 at different granularities.} Four predictions $P$
are compared with one reference segment $R$ (``sweep stairs'', $[0,5)$).
Shading marks time covered by a compatible segment on the other timeline.
PSD divides the covered duration on both rows by their total duration
(\cref{eq:PSD}).}
\label{fig:PSD-example}
\end{figure}
\begin{figure*}[t]
  \centering
  \includegraphics[width=0.9\linewidth]{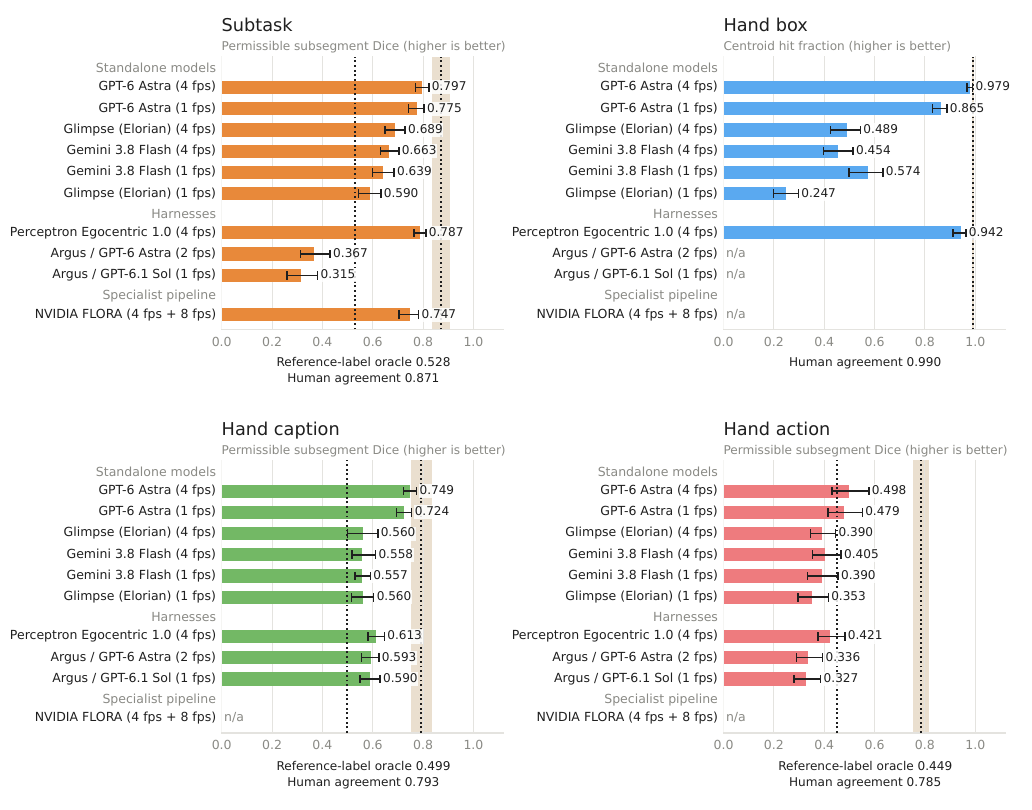}
  \caption{\textbf{Model performance against human agreement on EgoHome.}
    Scores for every system on the four annotation types: subtask segmentation
    (top left), hand boxes (top right), hand captions (bottom left) and hand
    actions (bottom right). Systems are grouped into standalone models,
    harnesses and specialist pipelines, and sorted within each group by subtask
    score. The shaded band and dotted line mark inter-annotator agreement
    (mean $\pm$ 95\% CI); the second dotted line marks the reference-label
    oracle (\cref{sec:sanity}) where one is defined. ``n/a'' marks outputs a system does not
    produce. Error bars are 95\% CIs from a bootstrap over the 46 source videos. Gemini hand-box timestamps are shifted by half a sampling interval
    (0.5\,s at 1\,fps, 0.125\,s at 4\,fps) to correct its early timestamps.
    }
  \label{fig:egohome_iaa_four_panel}
\end{figure*}

\section{Granularity-Aware Evaluation}
\label{sec:metrics}
We score each of the four annotation outputs in \cref{sec:annotations} against its
human-annotated reference. We use \emph{permissible subsegment Dice} (PSD, \cref{sec:PSD}) for subtask descriptions, hand-action labels, and hand captions. PSD credits compatible decompositions at different granularities. Hand boxes use
\emph{centroid hit fraction} (CHF, \cref{sec:chf}).

\subsection{Permissible Subsegment Dice (PSD)}
\label{sec:PSD}
\paragraph{Motivation} One-to-one temporal metrics pair each predicted segment with at most one reference segment. They can penalize predictions that describe the same activity at a coarser or finer granularity. Scores then depend on segmentation conventions, which can vary across annotators and clips. PSD allows many-to-many matching, giving credit to temporally overlapping predictions whose labels are semantically compatible with the reference.

\paragraph{Worked example}
\Cref{fig:PSD-example} contrasts PSD with semantic F1@0.75, the one-to-one metric
used in WGO-Bench~\cite{macrodata2026}. We apply both metrics to four hypothetical predictions $P$ against the same reference $R$, a single segment ``sweep stairs'' with time interval $[0,5)$. Both metrics give full credit to an identical prediction (a). Splitting the segment into two compatible sub-steps (b) keeps full PSD credit but scores zero under semantic F1, because neither part (IoU 0.4 and 0.6) reaches the required overlap threshold of 0.75. A partly correct prediction (c) receives partial credit, and an aligned but incompatible label (d) receives none.

\paragraph{Compatibility}
Let $P$ and $R$ be the predicted and reference segment sets, and let $I(s)$ denote
the time interval of segment $s$. A compatibility judgment $J(s,s')\in\{0,1\}$
equals 1 when the two labels describe the same activity at the relevant
granularity, including permissible subtasks. Labels that are only broadly related
(e.g., a coarse label that merely \emph{contains} the reference activity) are not
accepted. For hand-specific outputs, $J=0$ across different hands. Hand-action
labels must match the closed-vocabulary verb after folding aliases and inflections; subtask descriptions and hand
captions use a language-model judge.

\paragraph{Definition}

PSD measures the fraction of total labeled time during which the predicted and reference annotations describe compatible activities. It allows valid differences in how activities are split into finer or coarser steps.

We define compatible coverage of a segment $s$ by a set of segments $S$ as
\begin{equation}
\label{eq:coverage}
 m(s,S)=\Bigl|\,I(s)\cap\!\!\bigcup_{s'\in S:\,J(s,s')=1}\!\! I(s')\Bigr|,
\end{equation}
where $|\cdot|$ is duration. Within a segment, the union counts time covered by multiple compatible matches only once. PSD combines the coverage in both directions:
\begin{equation}
\label{eq:PSD}
 \psd(P,R)=
 \frac{\sum_{p\in P}m(p,R)+\sum_{r\in R}m(r,P)}
      {\sum_{p\in P}|I(p)|+\sum_{r\in R}|I(r)|}\in[0,1].
\end{equation}
Unsupported predicted time and uncovered reference time both enlarge the
denominator without adding coverage, so PSD penalizes hallucination and omission
alike.

\paragraph{Properties and relation to frame-wise metrics}
PSD is symmetric in $P$ and $R$ and is zero when exactly one timeline is empty.
Eq.~\eqref{eq:coverage} imposes no assignment constraint on compatible segments.
For timelines without overlapping segments, an instant is covered exactly when
the active labels on the two timelines are compatible. PSD therefore measures
frame-wise accuracy under semantic compatibility, normalized over the labeled
time of both timelines. Splitting segments into compatible refinements leaves
the score unchanged. Like other frame-wise measures, PSD gives more weight to
long segments, penalizes boundary errors only by their duration, and does not
penalize over-segmentation. These limitations motivated the segmental edit score
and F1@$k$~\cite{lea2017temporal}. Those segment-level measures assume a single
reference granularity, which fine-grained annotation lacks (Sec.~\ref{sec:sanity}).
We use PSD to accommodate valid differences in granularity and report the
reference-label oracle and duration-binned scores as diagnostics of its limitations.

\paragraph{Judge configuration}
Open-vocabulary matching uses Gemini 3.5 Flash at temperature 0 with thinking disabled. Re-judging the same outputs changes aggregate scores by about $\pm0.01$. Full judge prompts are provided in the supplementary material.

\subsection{Centroid Hit Fraction (CHF)}
\label{sec:chf}
For one hand, let $F_p$ and $F_r$ be the sampled frames that have a predicted or
reference box, respectively. For each frame $i$, let $z_i=1$ if both boxes exist
and the predicted centroid lies inside the reference box, and $z_i=0$ otherwise.
Let $T_r$ be the frames from the hand's first to its last reference box (empty if it has none).
\begin{equation}
\label{eq:chf}
 \chf=\frac{1}{|F_r\cup(F_p\setminus T_r)|}\sum_{i\in F_r} z_i.
\end{equation}
Missed reference boxes and predicted boxes outside the hand's reference span both count
as errors. Predicted boxes while the hand is briefly out of view count as neither.

We prompt models at different frame rates (\cref{fig:egohome_iaa_four_panel}) and evaluate them at all reference frame timestamps at 30\,fps. We linearly interpolate model predictions between sampled boxes to obtain hand locations at intermediate timestamps.
\section{Benchmark Evaluation}
We evaluate ten baseline configurations across all 137 clips of our benchmark.\ One of them, Perceptron Egocentric 1.0~\cite{perceptron2026egocentric}, is our own annotation harness, developed at Perceptron AI, where the authors work. It is scored with the same data, judge, and evaluation code as every other system. 

\subsection{Overall results}\label{sec:systems}
The evaluated systems reach high aggregate scores on subtasks and hand boxes, but per-hand actions and captions remain difficult (\cref{fig:egohome_iaa_four_panel}). GPT-6 Astra \cite{openai2026gpt6astra} at 4\,fps scores highest on all four outputs (0.797 subtask PSD, 0.498 hand-action PSD, 0.749 hand-caption PSD, 0.979 CHF). It receives timestamped frames rather than native video. Gemini and Glimpse receive native video, and Argus and FLORA run their own pipelines. Our harness{} is statistically tied with Astra on subtasks (0.787; $\Delta = 0.010$, 95\% CI $[-0.016, 0.035]$) and close on boxes (0.942). It trails on hand actions (0.421) and captions (0.613), where all paired CIs exclude zero. FLORA \cite{leng2026floraopenmodelsuite} reaches 0.747 on subtasks.

Hand-action PSD is below 0.50 for every configuration. A predicted action must match the reference's Ego4D FHO verb class after folding aliases and inflections, a stricter test than the judge-based matching for subtasks and captions. A reference-label oracle (0.449, \cref{sec:sanity}) exceeds every system but GPT-6 Astra. The hand-action task requires fine-grained verb distinctions, such as \emph{take} versus \emph{lift} or \emph{put} versus \emph{arrange}.

\paragraph{Subtask--hand agreement} We use the shared annotation timeline to test whether a correct subtask description coincides with correct hand actions. Sampling every 10\,ms, we mark the subtask correct when a judge-compatible prediction covers the reference subtask, and a hand's action correct when the predicted verb class matches. For every system, hand-action accuracy is 0.03--0.11 higher when the subtask is correct (all 95\% CIs exclude zero). Even then, at least one hand's action is wrong 52--68\% of the time (52\% for GPT-6 Astra at 4\,fps). When the two hands perform different actions, systems assign both the same verb 14--44\% of the time. Detecting this error requires synchronized per-hand annotations. Common errors include confusion between near-synonymous verbs (\emph{arrange}/\emph{adjust}, \emph{fold}/\emph{hold}) and unlabeled supporting hands. These are correlations, not causal effects.

\begin{table*}[t]
\centering\small
\setlength{\tabcolsep}{4pt}
\caption{\textbf{PSD within reference windows, grouped by reference-segment duration.} For each bin, we keep only its reference segments, clip predictions to their spans, and recompute PSD. We average over clips containing at least one reference segment in that bin. Bins are $[0,0.5)$, $[0.5,1)$, and ${\geq}1$\,s. All-clip scores appear in Figure~\ref{fig:egohome_iaa_four_panel}. Bold marks the highest value per column. FLORA produces subtasks only.}
\label{tab:duration}
\begin{fitwidth}\begin{tabular}{@{}lrrrrrrrrr@{}}
\toprule
& \multicolumn{3}{c}{Subtask} & \multicolumn{3}{c}{Hand action} & \multicolumn{3}{c}{Hand caption} \\
\cmidrule(lr){2-4}\cmidrule(lr){5-7}\cmidrule(l){8-10}
System & $<0.5$\,s & 0.5--1\,s & ${\geq}1$\,s & $<0.5$\,s & 0.5--1\,s & ${\geq}1$\,s & $<0.5$\,s & 0.5--1\,s & ${\geq}1$\,s \\
\midrule
GPT-6 Astra (4\,fps) \cite{openai2026gpt6astra} & 0.503 & \textbf{0.649} & \textbf{0.831} & \textbf{0.422} & \textbf{0.415} & \textbf{0.531} & \textbf{0.560} & \textbf{0.642} & \textbf{0.830} \\
GPT-6 Astra (1\,fps) \cite{openai2026gpt6astra} & \textbf{0.595} & 0.500 & 0.807 & 0.341 & 0.355 & 0.520 & 0.415 & 0.575 & 0.800 \\
Perceptron Egocentric 1.0 (4\,fps) \cite{perceptron2026egocentric} & 0.559 & 0.615 & 0.814 & 0.298 & 0.286 & 0.461 & 0.447 & 0.446 & 0.678 \\
NVIDIA FLORA \cite{leng2026floraopenmodelsuite} & 0.579 & 0.615 & 0.777 & \na & \na & \na & \na & \na & \na \\
Glimpse (Elorian) (4\,fps) \cite{elorian2026glimpse} & 0.380 & 0.410 & 0.720 & 0.193 & 0.212 & 0.433 & 0.281 & 0.351 & 0.625 \\
Glimpse (Elorian) (1\,fps) \cite{elorian2026glimpse} & 0.328 & 0.279 & 0.616 & 0.212 & 0.185 & 0.392 & 0.264 & 0.337 & 0.631 \\
Gemini 3.8 Flash (4\,fps)  \cite{google2026gemini38flash} & 0.375 & 0.392 & 0.695 & 0.206 & 0.273 & 0.435 & 0.343 & 0.379 & 0.618 \\
Gemini 3.8 Flash (1\,fps) \cite{google2026gemini38flash} & 0.361 & 0.320 & 0.670 & 0.191 & 0.252 & 0.436 & 0.295 & 0.383 & 0.619 \\
Argus / GPT-6 Astra \cite{li2026data2} & 0.135 & 0.133 & 0.381 & 0.321 & 0.268 & 0.358 & 0.414 & 0.490 & 0.647 \\
Argus / GPT-6.1 Sol \cite{li2026data2} & 0.098 & 0.106 & 0.332 & 0.262 & 0.205 & 0.355 & 0.433 & 0.441 & 0.648 \\
\bottomrule
\end{tabular}\end{fitwidth}
\end{table*}

\subsection{Metric sanity checks and oracle diagnostic}
\label{sec:sanity}

\begin{figure}[t]
  \centering
  \begin{tikzpicture}
\definecolor{psdblue}{HTML}{2A78D6}
\definecolor{semorange}{HTML}{EB6834}
\definecolor{inkmuted}{HTML}{52514E}
\definecolor{gridgray}{HTML}{D9D8D4}
\definecolor{shadefill}{HTML}{F2F1EE}
\pgfplotstableread{
y  psd   psdm  psdp  sem   semm  semp  seg
9  0.797 0.028 0.026 0.251 0.031 0.038 0.314
8  0.787 0.024 0.024 0.280 0.033 0.036 0.348
7  0.775 0.032 0.028 0.173 0.027 0.034 0.220
6  0.747 0.042 0.035 0.144 0.021 0.020 0.236
5  0.689 0.040 0.040 0.145 0.025 0.029 0.210
4  0.663 0.032 0.041 0.096 0.025 0.034 0.150
3  0.639 0.037 0.043 0.090 0.027 0.032 0.131
2  0.590 0.051 0.046 0.124 0.023 0.026 0.177
1  0.367 0.053 0.064 0.039 0.012 0.016 0.161
0  0.315 0.055 0.066 0.043 0.014 0.017 0.136
}\egohomescores
\begin{axis}[
  set layers, scale only axis, width=0.5\columnwidth, height=0.57\columnwidth,
  xmin=0, xmax=1, ymin=-0.6, ymax=9.6,
  xtick={0,0.2,...,1}, xticklabels={0.0,0.2,0.4,0.6,0.8,1.0},
  ytick={0,...,9}, yticklabels={
    Argus (GPT-6.1 Sol), Argus (GPT-6 Astra), {Glimpse, 1\,fps}, {Gemini 3.8 Flash, 1\,fps},
    {Gemini 3.8 Flash, 4\,fps}, {Glimpse, 4\,fps}, FLORA, {GPT-6 Astra, 1\,fps},
    {Perceptron Egocentric, 4\,fps}, {GPT-6 Astra, 4\,fps}},
  tick label style={font=\scriptsize}, xlabel style={font=\scriptsize}, xlabel={Score on EgoHome subtasks},
  xlabel shift=-2pt, ytick style={draw=none}, xtick style={inkmuted},
  axis x line*=bottom, axis y line*=left, y axis line style={draw=none}, axis line style={inkmuted},
  xmajorgrids, grid style={gridgray, line width=0.3pt}, axis on top=false,
  clip=false,
  legend columns=4, legend style={draw=none, fill=none, font=\scriptsize, at={(0.32,1.02)}, anchor=south,
    /tikz/every even column/.append style={column sep=6pt}},
  legend cell align=left,
]
\fill[shadefill, on layer=axis background] (axis cs:0.348,-0.6) rectangle (axis cs:1,9.6);
\draw[inkmuted, dashed, line width=0.4pt] (axis cs:0.348,-0.6) -- (axis cs:0.348,9.6);
\node[anchor=west, align=left, font=\tiny, text=inkmuted] at (axis cs:0.365,7.5)
  {best segment F1\\of any system (0.35)};
\addplot[psdblue, line width=1.1pt, forget plot, draw=none,
  error bars/.cd, x dir=both, x explicit, error bar style={line width=1.1pt, psdblue}, error mark=none]
  table[x=psd, y=y, x error minus=psdm, x error plus=psdp] {\egohomescores};
\addplot[semorange, forget plot, draw=none,
  error bars/.cd, x dir=both, x explicit, error bar style={line width=1.1pt, semorange}, error mark=none]
  table[x=sem, y=y, x error minus=semm, x error plus=semp] {\egohomescores};
\addplot[only marks, mark=diamond*, mark size=2.9pt, draw=white, fill=psdblue, line width=0.4pt]
  table[x=psd, y=y] {\egohomescores};
\addlegendentry{PSD}
\addplot[only marks, mark=*, mark size=1.7pt, draw=white, fill=semorange, line width=0.4pt]
  table[x=sem, y=y] {\egohomescores};
\addlegendentry{Semantic F1}
\addplot[only marks, mark=o, mark size=1.7pt, draw=semorange, fill=white, line width=0.8pt]
  table[x=seg, y=y] {\egohomescores};
\addlegendentry{Segment F1}
\addlegendimage{inkmuted, line width=1.1pt}
\addlegendentry{95\% CI}
\end{axis}
\end{tikzpicture}
  \caption{\textbf{EgoHome subtask scores under PSD and WGO-Bench semantic F1.}
  Bars are 95\% confidence intervals from a bootstrap over source videos.
  Semantic F1 (filled) cannot exceed segment F1 (hollow; the same one-to-one
  matching with labels ignored), and no system's segment F1 exceeds 0.35
  (dashed line). PSD ranks systems similarly (Kendall $\tau = 0.78$) across a
  wider range.}
  \label{fig:psd_vs_semf1}
\end{figure}
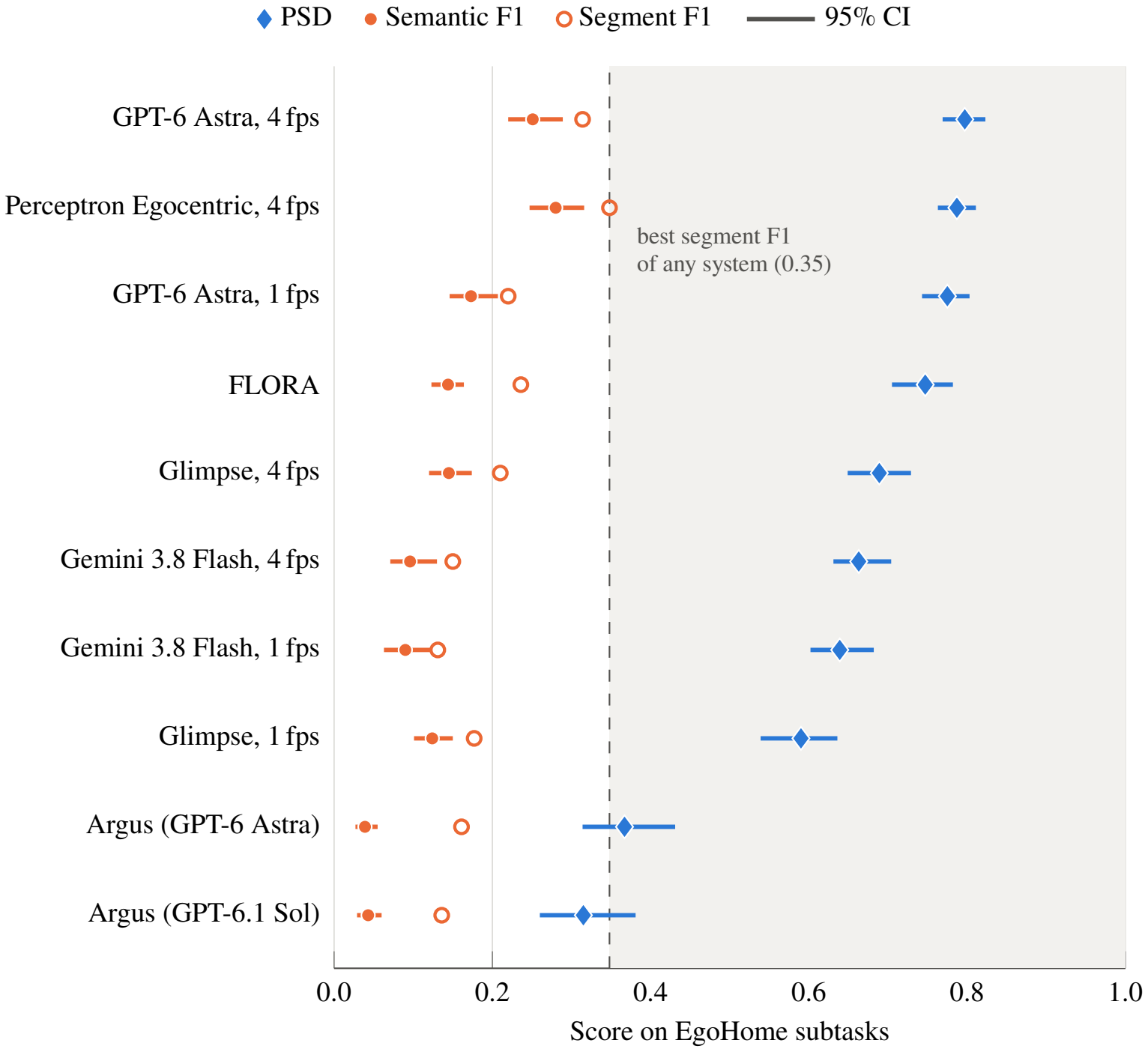

\paragraph{Comparison with a one-to-one metric}
We rescored all saved subtask predictions on \dataset with WGO-Bench's semantic F1, which matches each predicted segment to at most one reference segment at temporal IoU ${\geq}0.75$ 
and counts a match only if the judge also accepts the label.\footnote{We use the published rubric for semantic F1.} Segment F1 uses the same matching but ignores labels, so it measures temporal agreement alone and upper-bounds semantic F1. The two metrics, PSD and semantic F1, rank our
10 systems similarly (Kendall $\tau = 0.78$). Of the 45 system pairs, the 95\% CI of the paired difference excludes zero for 40 under PSD and 37 under semantic F1 (paired bootstrap over source videos). PSD spans a wider numerical range: no system exceeds 0.29 semantic F1, compared
with 0.80 PSD. Even with labels ignored, no system's segment F1 exceeds 0.35
(\cref{fig:psd_vs_semf1}), so the temporal matching criterion limits these scores.
This comparison shows how the matching convention affects scores; it does not
independently validate the semantic judgments credited by PSD.

\paragraph{Oracle diagnostic}
Our reference-label oracle (dotted line in \cref{fig:egohome_iaa_four_panel})
assigns the ground-truth label covering the most total time to a single segment
spanning the whole clip.
It scores 0.528 PSD on subtasks (well below the top systems), 0.449 on hand actions,
and 0.499 on hand captions. On hand actions, it beats every configuration except
the two GPT-6 Astra settings. These scores show that PSD can credit a dominant
label without accurate event boundaries. We also score the oracle with WGO-Bench's one-to-one matching at temporal IoU ${\geq}0.75$ (\cref{fig:psd_vs_semf1}). Its subtask segment F1, which ignores labels and thus upper-bounds semantic F1, is at most 0.020, below every system's semantic F1 (minimum 0.039). On hand actions, where labels must share a verb class, its semantic F1 is 0.018, again below every system (minimum 0.035). The system ranking stays close to PSD's (Kendall $\tau = 0.78$). The supplement reports results for other thresholds and for captions. We also report agreement by reference-segment duration in \cref{sec:short_segments} to examine
performance within brief reference windows.

\subsection{Agreement by reference-segment duration}\label{sec:short_segments}
\Cref{tab:duration} groups reference segments by duration into bins $[0,0.5)$\,s, $[0.5,1)$\,s, and ${\geq}1$\,s. For each bin, we keep its reference segments and clip predictions to their intervals. We recompute PSD and average over clips containing at least one reference segment in that bin. The resulting score measures compatible temporal agreement within reference windows. Because reference boundaries define the windows, a compatible prediction spanning an entire short reference segment can receive full credit without recovering either boundary.

On all three tasks, every configuration has lower PSD within reference windows below 0.5\,s than at ${\geq}1$\,s. The gaps are 0.328, 0.109, and 0.270 (subtask, action, caption) for GPT-6 Astra at 4\,fps, and 0.255, 0.163, and 0.231 for our harness.

GPT-6 Astra at 1\,fps has the best sub-half-second subtask score (0.595 vs.\ 0.503 at 4\,fps), and FLORA is second (0.579). GPT-6 Astra at 4\,fps leads the longer subtask bins and all caption bins. The shortest subtask bin contains only 30 reference segments,
compared with 402 hand-action segments and 320 hand-caption
segments, which limits confidence in these subtask rankings.

\subsection{Sampling-rate comparisons}
Increasing the sampling rate gives uneven gains on temporal tasks and does not consistently improve hand-box scores. From 1 to 4\,fps, GPT-6 Astra improves by 0.019--0.025 on subtasks, actions, and captions (absolute score differences, as throughout this section), while its cost rises nearly fourfold, from \$65.07 to \$244.66 per video-hour. On subtasks, Glimpse gains 0.099 (95\% CI $[0.047, 0.154]$) and Gemini \cite{google2026gemini38flash} 0.024 ($[-0.001, 0.051]$); neither improves meaningfully on captions.

GPT-6 Astra's sub-half-second caption score rises by 0.145 and its 0.5--1\,s subtask score by 0.149, while its sub-half-second subtask score falls by 0.092 (0.595 to 0.503). With one run per GPT-6 Astra setting, these mixed results do not establish that short events benefit from finer temporal evidence.

For boxes, Gemini's CHF falls by 0.120 (0.574 to 0.454; CI $[0.018, 0.198]$), while GPT-6 Astra
and Glimpse \cite{elorian2026glimpse} improve.
\section{Discussion and Limitations}
\label{sec:discussion}

Performance and matching rules differ across the four annotation tasks. Categorical actions require the same verb class after normalizing aliases and inflections, while subtasks and captions use judge-based compatibility. Agreement is also lower within brief reference windows. Per-hand action accuracy is only modestly higher when the subtask description is correct (\cref{sec:systems}).

EgoHome covers approximately two hours of household activities, which limits scene and task diversity and may not represent more complex manipulation tasks. On subtasks, 40 of 45 system pairs differ significantly (\cref{sec:sanity}). Synthetic initialization may bias the final annotations despite human review and the reported inter-annotator agreement. PSD measures compatible temporal coverage and may credit coarse predictions that miss precise action boundaries.

\section{Conclusion}
\label{sec:conclusion}

We introduced \dataset, the first benchmark that evaluates subtask descriptions, hand localization, categorical hand actions, and hand captions on the same egocentric videos, together with PSD, a metric that credits compatible descriptions at any temporal granularity while exposing coarse predictions through oracle and one-to-one diagnostics. Benchmarking ten configurations of frontier VLMs, annotation harnesses, and a specialist pipeline reveals a consistent gap: the best system is within 0.07 of human agreement on subtasks but 0.29 below it on hand actions, and even when a subtask is described correctly, at least one hand's action is wrong more than half the time. Task-level understanding therefore does not imply hand-level understanding, and annotation systems for robot learning should be evaluated per hand, not only per task.

\section*{LLM Usage Statement}
\paragraph{Research}
We used Anthropic's Claude Opus 5.5 via Claude Code to develop
evaluation, scoring, and analysis scripts, run evaluations,
calculate costs from billing records, and prepare figures.
We used Google's Gemini 3.5 Flash to judge subtask and caption
matches (\cref{sec:metrics}). All evaluated systems use LLMs as described in \cref{sec:systems}. The authors reviewed and revised the generated code and verified the reported results.

\paragraph{Paper writing and editing}
We used OpenAI Codex and Anthropic's Claude Opus 5.5 via Claude Code to draft and revise portions of the manuscript, including the experimental setup. We also used these LLMs to review earlier versions of the manuscript.

\section*{Conflict of interest}
All authors work at Perceptron AI, which develops Perceptron Egocentric 1.0~\cite{perceptron2026egocentric}, one of the evaluated systems. Every system, including ours, was scored on the same clips with the same judge and the released evaluation code.

\section*{Acknowledgments}
We thank HumanSignal, our data collection partner, the five annotators, and the camera wearers who allowed their recordings to be used for research.

\clearpage
\appendix
\setcounter{figure}{0}\setcounter{table}{0}
\renewcommand{\thefigure}{S\arabic{figure}}\renewcommand{\thetable}{S\arabic{table}}
\noindent This supplement supports the main paper in five parts.
\begin{itemize}[leftmargin=*,itemsep=2pt,topsep=2pt]
\item \Cref{sec:supp_data} (\textbf{Dataset Details}) describes what EgoHome contains: the chore breakdown, the full subtask duration distribution (as described in Sec.~3.4), label statistics, annotation effort, and inter-annotator agreement.
\item \Cref{sec:supp_metrics} (\textbf{Metric Details}) gives the exact scoring rules for PSD and CHF (as described in Sec.~4), so that our scores can be reproduced.
\item \Cref{sec:supp_judge} (\textbf{Judge and Inference Settings}) gives the full judge prompt, tests how sensitive the rankings are to judge errors, and describes how each system was run.
\item \Cref{sec:supp_qualitative} (\textbf{Qualitative Examples}) shows four annotated timelines illustrating what PSD credits and what it penalizes.
\item \Cref{sec:supp_results} (\textbf{Additional Results}) backs up the results of Sec.~5 with confidence intervals and significance tests, other metrics (one-to-one F1 at other IoU thresholds as described in Sec.~5.2, boundary F1, and IoU for hand boxes), and breakdowns by chore and by hand.
\end{itemize}

\section{Dataset Details}
\label{sec:supp_data}

\paragraph{Data and code availability}
The EgoHome dataset (videos and all four annotation types for the 137 clips) and the evaluation code, including the judge prompt in \cref{sec:supp_judge}, are publicly released.\ The dataset is at \url{https://huggingface.co/datasets/PerceptronAI/EgoHome} (CC BY-NC 4.0) and the code at \url{https://github.com/perceptron-ai-inc/egohome_public_release} (MIT).

\paragraph{Chores}
\Cref{tab:supp_chores} shows how the 46 source videos are distributed over 15 household chores, grouped by the main hand activity. Folding laundry is the largest single chore (40\% of video time and over half of all hand-action segments); the other 14 chores together make up the remaining 60\%.

\begin{table}[!htb]
\centering\scriptsize
\setlength{\tabcolsep}{2.5pt}
\caption{\textbf{Chores in EgoHome}, grouped by the main hand activity. Every clip of a source video shows one chore; chores were assigned from each video's subtask labels. Group rows (italic) sum their chores. Min: minutes of video.}
\label{tab:supp_chores}
\colfit{\begin{tabular}{@{}lrrrrrr@{}}
\toprule
Chore & Videos & Clips & Min & \% time & Subtasks & Hand actions \\
\midrule
\textit{Folding and arranging cloth} & 12 & 54 & 49.1 & 41.1 & 873 & 2{,}638 \\
\quad Folding laundry & 10 & 51 & 47.6 & 39.8 & 852 & 2{,}579 \\
\quad Making the bed & 2 & 3 & 1.5 & 1.3 & 21 & 59 \\
\midrule
\textit{Washing, scrubbing, and wiping} & 20 & 41 & 33.1 & 27.7 & 516 & 1{,}067 \\
\quad Washing dishes by hand & 4 & 15 & 14.0 & 11.7 & 234 & 528 \\
\quad Cleaning the sink & 4 & 7 & 5.8 & 4.8 & 115 & 237 \\
\quad Cleaning the stovetop & 2 & 4 & 3.5 & 2.9 & 48 & 73 \\
\quad Cleaning the toilet & 2 & 4 & 2.5 & 2.1 & 28 & 42 \\
\quad Dusting and wiping surfaces & 2 & 3 & 2.1 & 1.8 & 19 & 43 \\
\quad Wiping the refrigerator & 2 & 3 & 2.1 & 1.7 & 30 & 67 \\
\quad Cleaning windows & 2 & 3 & 1.7 & 1.4 & 19 & 33 \\
\quad Cleaning the microwave & 2 & 2 & 1.6 & 1.3 & 23 & 44 \\
\midrule
\textit{Picking up and placing objects} & 8 & 25 & 21.5 & 18.0 & 409 & 1{,}058 \\
\quad Loading, unloading, and putting away dishes & 4 & 14 & 11.9 & 9.9 & 234 & 641 \\
\quad Organizing the refrigerator & 2 & 7 & 6.0 & 5.0 & 130 & 311 \\
\quad Taking out the trash & 2 & 4 & 3.6 & 3.0 & 45 & 106 \\
\midrule
\textit{Sweeping and mopping} & 6 & 17 & 15.8 & 13.3 & 126 & 269 \\
\quad Sweeping or mopping floors, stairs, and decks & 5 & 16 & 15.1 & 12.6 & 121 & 260 \\
\quad Raking and clearing yard debris & 1 & 1 & 0.7 & 0.6 & 5 & 9 \\
\midrule
Total & 46 & 137 & 119.5 & 100.0 & 1{,}924 & 5{,}032 \\
\bottomrule
\end{tabular}}
\end{table}

\paragraph{Subtask durations}
\Cref{tab:supp_subtask_duration} gives the full subtask duration distribution described in Sec.~3.4 of the main paper. Counts use full-precision segment boundaries and half-open bins.

\begin{table}[h]
\centering\small
\caption{\textbf{Subtask duration distribution.} The six bins sum to 1,924 segments. The 90th percentile uses the nearest-rank method.}
\label{tab:supp_subtask_duration}
\begin{tabular}{@{}lr@{}}
\toprule
Statistic & Value \\
\midrule
Minimum / maximum & 0.16 / 55.1\,s \\
Median / mean & 2.50 / 3.57\,s \\
90th percentile & 7.34\,s \\
\midrule
$[0, 0.5)$\,s & 30 \\
$[0.5, 1)$\,s & 118 \\
$[1, 2)$\,s & 561 \\
$[2, 5)$\,s & 834 \\
$[5, 10)$\,s & 277 \\
${\geq}10$\,s & 104 \\
\bottomrule
\end{tabular}
\end{table}

\paragraph{Labels and visibility}
Across the three temporal layers, the mean segment duration is 2.62\,s. The ten most frequent hand-action verbs are \emph{hold} (802 segments), \emph{take} (615), \emph{put} (595), \emph{fold} (427), \emph{move} (310), \emph{arrange} (257), \emph{adjust} (227), \emph{smooth} (214), \emph{lift} (207), and \emph{wash} (163). Over all 215,175 video frames, the left hand is visible in 97.2\%, the right hand in 97.1\%, both in 94.7\%, and neither in 0.5\%. The 214,084 frames with at least one box carry the 417,912 released boxes.

\paragraph{Release format}
Each clip record contains the video, its source-video identifier and starting offset, frame rate, resolution, the 30\,fps left/right box tracks, the subtask segments, and the left/right action and caption segments. Times are in seconds from the clip start. Benchmark statistics and all reported scores use full-precision segment boundaries.

\paragraph{Annotation effort and agreement}
\Cref{tab:supp_effort} reports active annotation time per layer and agreement between the synthetic initialization and the final human-reviewed labels, scored with the benchmark metrics. The per-layer effort values sum to 116.0 minutes because each is rounded separately; the measured total is 115.9. The final labels differ substantially from the initialization (PSD 0.61--0.77 on the temporal layers), so annotators corrected the synthetic labels rather than accepting them. \Cref{tab:supp_iaa} reports inter-annotator agreement on a one-hour subset that two annotators labeled independently.

\begin{table}[h]
\centering\small
\caption{\textbf{Annotation effort and initialization agreement.} Effort is active annotation minutes per minute of video. Agreement compares the synthetic initialization with the final labels.}
\label{tab:supp_effort}
\begin{tabular}{@{}lrr@{}}
\toprule
Annotation & Effort & Agreement \\
\midrule
Hand boxes    & 41.7 & 0.932 CHF \\
Subtasks      & 17.1 & 0.766 PSD \\
Hand actions  & 24.6 & 0.613 PSD \\
Hand captions & 32.6 & 0.688 PSD \\
\midrule
All four      & 115.9 & \na \\
\bottomrule
\end{tabular}
\end{table}

\begin{table}[h]
\centering\small
\caption{\textbf{Inter-annotator agreement} on a one-hour subset annotated independently by two annotators, scored with the benchmark metrics. Mean $\pm$ 95\% CI over clips.}
\label{tab:supp_iaa}
\begin{tabular}{@{}lc@{}}
\toprule
Task & IAA \\
\midrule
Subtasks (PSD) & $0.871 \pm 0.034$ \\
Hand boxes (CHF) & $0.990 \pm 0.004$ \\
Hand actions (PSD) & $0.785 \pm 0.033$ \\
Hand captions (PSD) & $0.793 \pm 0.043$ \\
\bottomrule
\end{tabular}
\end{table}

\section{Metric Details}
\label{sec:supp_metrics}

\paragraph{How PSD is computed}
\begin{itemize}[leftmargin=*,itemsep=2pt,topsep=2pt]
\item \textit{One score per clip:} Each clip receives one PSD per task, and the benchmark score is the average over the 137 clips. For hand tasks, the left and right hands are scored together: their durations and overlaps are added up before dividing, which gives one PSD per clip rather than an average of two per-hand scores.
\item \textit{Empty timelines:} If neither the prediction nor the reference has any segments, the clip scores 1. If only one of them is empty, it scores 0.
\item \textit{When two labels are compatible:} For subtasks and captions, the judge decides (\cref{sec:supp_judge}). Two exceptions skip the judge: labels that are identical apart from capitalization are always compatible, and an empty label is never compatible. Hand actions do not use the judge. Both labels are mapped to Ego4D verb classes, and they are compatible if the classes match. A label with no verb class never matches.
\item \textit{Duration bins:} For the duration-binned scores (Sec.~5.3 of the main paper), each bin keeps only reference segments of that length, and predictions are clipped to those segments before scoring.
\end{itemize}

\paragraph{Properties of PSD}
\begin{itemize}[leftmargin=*,itemsep=2pt,topsep=2pt]
\item \textit{Dice form:} Let $C$ be the time during which a predicted and a reference segment overlap and have compatible labels. When segments within each timeline do not overlap and compatibility is symmetric, PSD $=2C/(A+B)$, where $A$ and $B$ are the total predicted and reference durations. This is the Dice coefficient, so PSD lies in $[0,1]$.
\item \textit{Splitting a segment does not change PSD:} by design, since a system may correctly describe an activity at a finer or coarser granularity than the reference (Sec.~4.1). If a segment is split into consecutive pieces that are each compatible with the same reference segments as the original, total duration and compatible overlap stay the same, so PSD is unchanged (\cref{fig:supp_timeline}). Incompatible pieces lose their credit. PSD also does not penalize overlapping predictions: duplicating a correct segment leaves the score unchanged. Reference hand tracks never overlap, and only a few reference subtasks do.
\end{itemize}

\paragraph{Centroid hit fraction (CHF)}
\begin{itemize}[leftmargin=*,itemsep=2pt,topsep=2pt]
\item \textit{Hits:} A reference frame counts as a hit for a hand when the system's box for that hand has its center inside the reference box. Between the frames a system predicts, its boxes are linearly interpolated.
\item \textit{Errors:} A predicted box counts as an error when it falls outside the time span of that hand's reference track: before the hand first appears, after it last appears, or anywhere in a clip where that hand never appears.
\item \textit{Score:} CHF $=$ hits $/$ (reference boxes $+$ error boxes). A clip with no reference and no predicted boxes scores 1.
\item \textit{Gaps:} If a hand leaves the view and returns, predicted boxes during the gap count as neither hits nor errors.{} The set $T_r$ in Eq.~(3) of the main paper excludes them.
\item \textit{Gemini timing correction:} Gemini's box timestamps run about half a sampling interval early, so we shift them later by 0.5\,s at 1\,fps and 0.125\,s at 4\,fps. Without the shift, Gemini's change from 1 to 4\,fps is $-0.078$ (95\% CI $[-0.152, 0.018]$).
\end{itemize}

\section{Judge and Inference Settings}
\label{sec:supp_judge}

\paragraph{Judge configuration}
Whenever a predicted subtask or caption overlaps a reference segment in time, the judge decides whether their two labels describe the same activity. Each call shows the judge exactly one such pair of labels, using the prompt below. A pair of labels that occurs more than once is judged once and the answer reused. The judge is Gemini~3.5 Flash (temperature 0, reasoning disabled, at most 4,096 output tokens). Re-running the judge on the same outputs changes aggregate scores by about $\pm0.01$. No hand-action result depends on the judge: those labels are compared by Ego4D verb class. The prompt accepts a coarser or finer description of the same physical action (e.g., ``wash the dishes'' for ``scrub the plate''). It tells the judge to reject labels that describe a broader activity without naming that action (Sec.~4.1 of the main paper), and generic labels such as ``doing chores''.

\begin{quote}\footnotesize\ttfamily\raggedright
You are grading a human annotator against a gold reference for egocentric video \{subtask descriptions | hand activity captions\}. The two labels describe time segments that overlap; decide if they are talking about the SAME underlying activity.\\
Gold label: "\{reference\}"\\
Annotator label: "\{prediction\}"\\
Be lenient about WORDING, OBJECTS, and SURFACES: match=true across synonyms, paraphrases, different objects/tools/surfaces, and finer-vs-coarser detail, PROVIDED the same physical hand ACTION is being performed (e.g. "vacuuming the stairs with the hose" \textasciitilde{} "vacuuming the floor" --- both vacuuming; "wash the dishes" \textasciitilde{} "scrub the plate" --- both washing/scrubbing).\\
But the ACTION itself must be the same: return match=false when the manipulation differs, EVEN IF the same object is mentioned (e.g. "vacuuming the stairs with the hose" vs "holding the vacuum cleaner" --- vacuuming vs holding; "wiping a window" vs "opening a drawer"), or when one is empty/placeholder.\\
A label that names no specific physical action never matches a specific one: generic descriptions such as "doing chores", "cleaning up", "working in the kitchen", "doing the task" or "using the hands" are match=false against any specific activity.\\
When genuinely ambiguous, lean match=false.\\
Return only JSON: \{"match": true|false, "rationale": "short reason"\}
\end{quote}

\paragraph{Judge sensitivity}
To test how much the subtask ranking depends on the judge, we flipped a random fraction of the 34,111 judged label pairs (50 seeds per setting) and re-scored all systems. With 10\% of verdicts flipped at random, the ranking barely changes (mean Kendall $\tau=0.96$ with the published ranking; 5th percentile 0.87). A judge that accepts too much matters least: flipping 20\% of rejections to acceptances leaves $\tau=0.99$. Only the order of the top three systems, which lie within 0.012 of each other, is sensitive. This test covers subtasks; for Gemini~3.8 Flash and Glimpse at 1\,fps it uses the rescored verdicts behind their F1 values (PSD 0.645 and 0.594).

\paragraph{System inference}
GPT-6 Astra receives timestamped frames (768\,px) at 1 or 4\,fps; Gemini~3.8 Flash and Glimpse receive native video at 1 or 4\,fps. Argus runs its own pipeline with GPT-6 Astra at 2\,fps or GPT-6.1 Sol at 1\,fps. FLORA uses its \texttt{human} profile and default prompts and outputs subtasks only. Argus and FLORA outputs are only converted to the benchmark format. Empty or unparseable outputs are scored as empty predictions. Perceptron Egocentric~1.0 returned hand outputs for 136 of the 137 clips; for the remaining clip, its endpoint returned no response in any run, so that clip counts as an empty prediction in the main results and is left out of the duration-binned scores. Perceptron Egocentric~1.0's subtask score is the mean of three runs (0.791, 0.783, and 0.787), so any single run gives the same ranking; all other scores come from one run.

\clearpage
\section{Qualitative Examples}
\label{sec:supp_qualitative}
\begin{figure*}[p]
\centering\includegraphics[width=\textwidth,height=0.40\textheight,keepaspectratio]{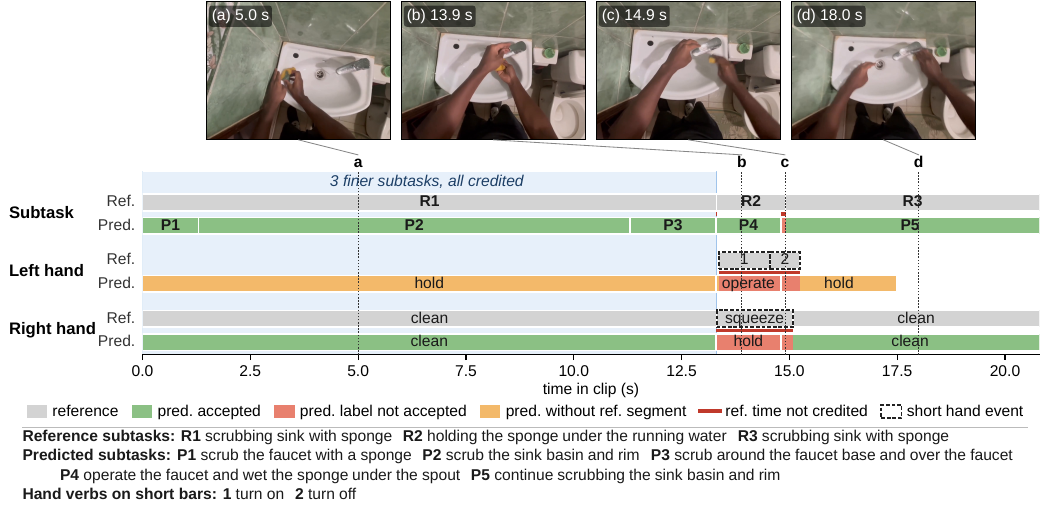}
\caption{\textbf{Credited by design: a finer split.} The model cuts one 13.3\,s reference subtask into three shorter ones, and PSD credits all three (20.68 of 20.80\,s). The short hand events (\emph{turn on}, \emph{turn off} and \emph{squeeze}, 0.7--1.8\,s each) are still mislabeled and get no credit. Sink scrubbing, clip \texttt{dec23089c8bb\_001}, 0--20.8\,s; over the whole clip, subtask PSD 0.950 and hand-action PSD 0.492.}
\label{fig:supp_timeline}
\vspace{8pt}
\centering\includegraphics[width=\textwidth,height=0.40\textheight,keepaspectratio]{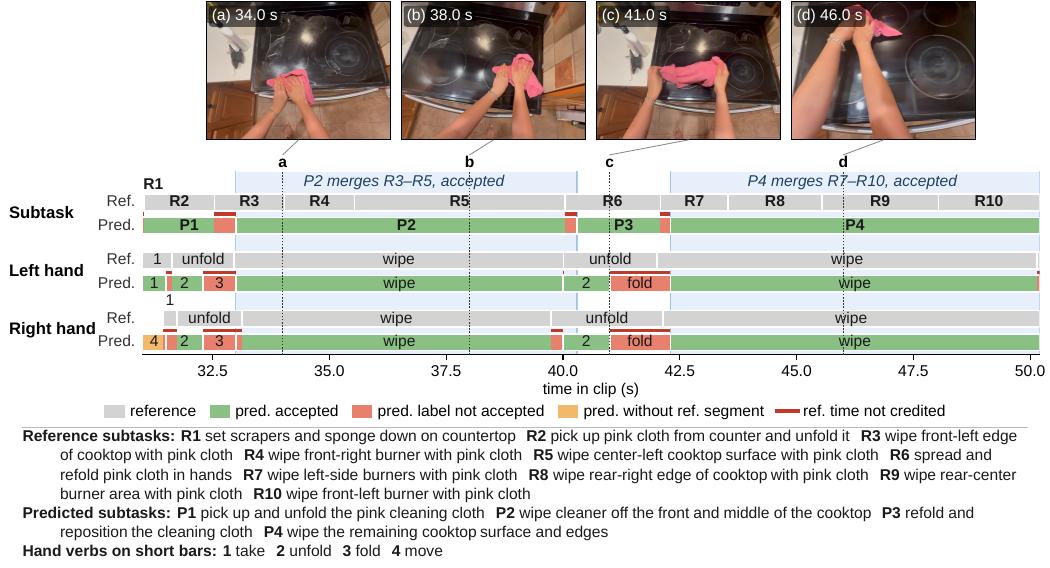}
\caption{\textbf{Credited by design: a coarser merge.} The reference has 10 subtasks here; the model predicts 4 broader ones that the judge accepts, so only 0.98 of 19.2\,s goes uncredited. One hand verb is wrong (\emph{fold} for \emph{unfold}). Stovetop cleaning, clip \texttt{3f0f0dd4acbd\_001}, 31.0--50.2\,s; whole-clip PSD 0.970 (subtask) and 0.819 (hand action).}
\label{fig:supp_stovetop}
\end{figure*}

\begin{figure*}[p]
\centering\includegraphics[width=\textwidth,height=0.40\textheight,keepaspectratio]{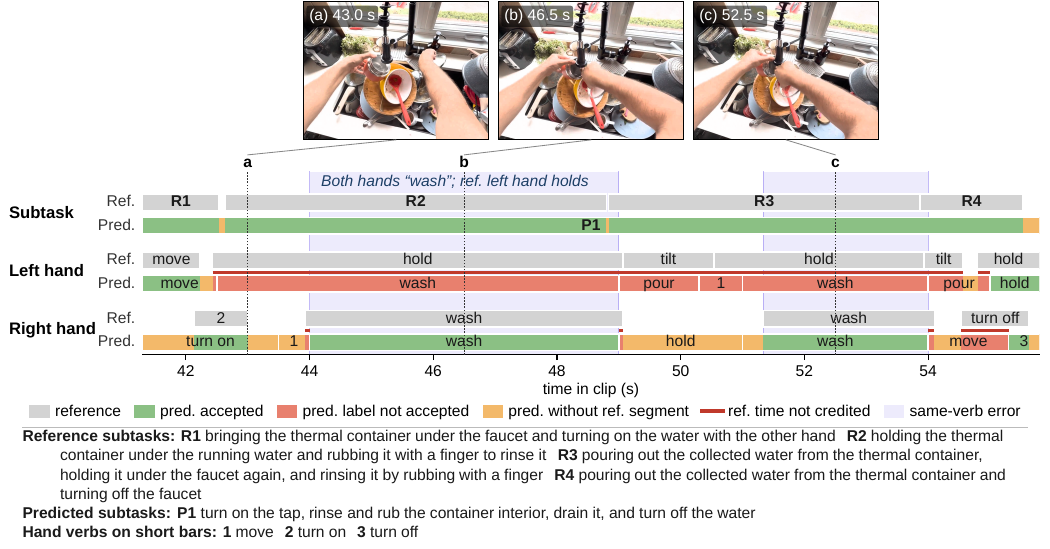}
\caption{\textbf{Penalized: right subtask, wrong hands.} The subtask is accepted, but the model labels both hands \emph{wash}; in the reference, the left hand only holds the container. That costs 12.3 of the 14.1\,s of left-hand time. The shaded band marks where the model gives both hands the same verb although the reference does not. Container washing, clip \texttt{6899d655fc50\_001}, 41.3--55.8\,s; whole-clip hand-action PSD 0.371.}
\label{fig:supp_bimanual}
\vspace{8pt}
\centering\includegraphics[width=\textwidth,height=0.40\textheight,keepaspectratio]{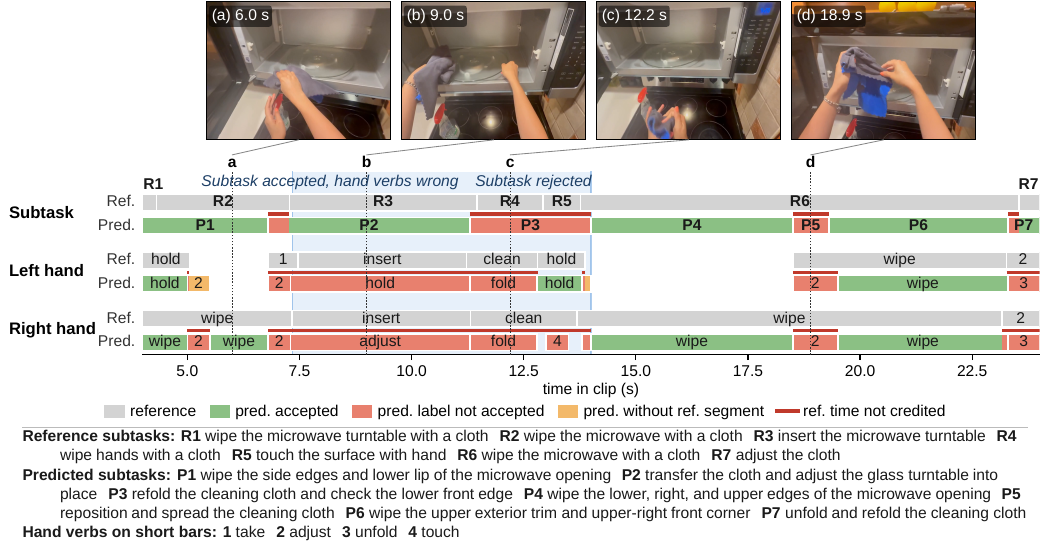}
\caption{\textbf{Penalized: right subtask, wrong hands, then a wrong subtask.} The model recognizes the turntable insertion as a subtask but labels the hands \emph{hold} and \emph{adjust} instead of \emph{insert}. Its next subtask, ``refold the cleaning cloth and check the lower front edge,'' is rejected against all four overlapping reference subtasks. The reference's left-hand \emph{insert} is debatable, since that hand mostly holds the cloth. Microwave cleaning, clip \texttt{898a9f750db6\_001}, 4.0--24.0\,s; whole-clip PSD 0.821 and 0.592.}
\label{fig:supp_microwave}
\end{figure*}

Figures~\ref{fig:supp_timeline}--\ref{fig:supp_microwave} show four annotated timelines from GPT-6 Astra at 4\,fps. Figures~\ref{fig:supp_timeline} and~\ref{fig:supp_stovetop} show compatible finer and coarser subtask segmentations, which PSD credits by design; Figures~\ref{fig:supp_bimanual} and~\ref{fig:supp_microwave} show errors it penalizes, where a correct subtask comes with wrong hand actions. Predicted segments are colored per instant with the PSD acceptance rules: green where the overlapping reference label is accepted, red where it is not, and orange where no reference segment exists. A red bar under a reference segment marks reference time that receives no credit. Frames are center crops; no faces are visible in the footage shown.

\section{Additional Results}
\label{sec:supp_results}
The paragraphs below follow Sec.~5 of the main paper in order, then check the CHF metric and break the results down by chore and by hand.

\paragraph{Main results (Sec.~5.1)}
\Cref{tab:supp_ci} adds 95\% CIs to the main results. Even with two hours of video, paired cluster-bootstrap tests separate 89\% of system pairs on subtasks, 69\% on hand actions, 50\% on hand captions, and 95\% on hand boxes; differences as small as 0.02 are detected, and no unseparated pair differs by more than 0.053. Because Argus runs on GPT-6 Astra, the two also form a same-model comparison: inside the Argus harness, GPT-6 Astra's subtask PSD drops from 0.775--0.797 to 0.367 and its hand-action PSD from 0.479--0.498 to 0.336, so the same model can score very differently depending on the pipeline around it.

\begin{table*}[t]
\centering\footnotesize
\caption{\textbf{Main results with 95\% confidence intervals.} Means over 137 clips with percentile CIs from a cluster bootstrap over the 46 source videos ($B=10{,}000$). Subtask, hand action, and hand caption use PSD; hand box uses CHF. The oracle CI is shown for hand actions, the only task where its per-clip scores need no judge.}
\label{tab:supp_ci}
\begin{fitwidth}\begin{tabular}{@{}lcccc@{}}
\toprule
System & Subtask & Hand action & Hand caption & Hand box \\
\midrule
\multicolumn{5}{@{}l}{\textit{Standalone models}} \\
\quad GPT-6 Astra (1\,fps) & 0.775 [0.743, 0.804] & 0.479 [0.415, 0.551] & 0.724 [0.694, 0.755] & 0.865 [0.831, 0.887] \\
\quad GPT-6 Astra (4\,fps) & 0.797 [0.769, 0.823] & 0.498 [0.430, 0.577] & 0.749 [0.723, 0.774] & 0.979 [0.967, 0.989] \\
\quad Gemini 3.8 Flash (1\,fps) & 0.639 [0.600, 0.685] & 0.390 [0.333, 0.455] & 0.557 [0.529, 0.590] & 0.574 [0.498, 0.633] \\
\quad Gemini 3.8 Flash (4\,fps) & 0.663 [0.631, 0.704] & 0.405 [0.353, 0.467] & 0.558 [0.517, 0.611] & 0.454 [0.398, 0.515] \\
\quad Glimpse (1\,fps) & 0.590 [0.543, 0.632] & 0.353 [0.296, 0.416] & 0.560 [0.515, 0.604] & 0.247 [0.198, 0.297] \\
\quad Glimpse (4\,fps) & 0.689 [0.649, 0.729] & 0.390 [0.346, 0.445] & 0.560 [0.500, 0.620] & 0.489 [0.424, 0.544] \\
\midrule
\multicolumn{5}{@{}l}{\textit{Harnesses}} \\
\quad Argus / GPT-6 Astra & 0.367 [0.314, 0.431] & 0.336 [0.289, 0.394] & 0.593 [0.556, 0.624] & \na \\
\quad Argus / GPT-6.1 Sol & 0.315 [0.260, 0.381] & 0.327 [0.279, 0.386] & 0.590 [0.550, 0.629] & \na \\
\quad Perceptron Egocentric 1.0 & 0.787 [0.763, 0.811] & 0.421 [0.375, 0.482] & 0.613 [0.582, 0.646] & 0.942 [0.911, 0.963] \\
\midrule
\multicolumn{5}{@{}l}{\textit{Specialist pipeline}} \\
\quad NVIDIA FLORA & 0.747 [0.705, 0.782] & \na & \na & \na \\
\midrule
Reference-label oracle & \na & 0.449 [0.401, 0.509] & \na & \na \\
\bottomrule
\end{tabular}\end{fitwidth}
\end{table*}

\paragraph{Subtask--hand agreement (Sec.~5.1)}
\Cref{tab:supp_subtask_hand} gives the per-system numbers behind the main paper's subtask--hand analysis. Some errors involve near-synonymous verb classes (\emph{arrange}/\emph{adjust}, \emph{clean}/\emph{wipe}), so part of the hand-action gap reflects the granularity of the Ego4D vocabulary.

\begin{table*}[t]
\centering\small
\caption{\textbf{Subtask--hand agreement} (time-weighted over 137 clips, 10\,ms grid). The most frequent confusions during correctly described subtask time are \emph{arrange}$\to$\emph{adjust}, an unlabeled supporting hand during \emph{hold}, \emph{fold}$\to$\emph{hold}, and \emph{arrange}$\to$\emph{pull}. $P(S)$: fraction of reference-subtask time where a judge-compatible predicted subtask covers it. $P(A)$: fraction of reference hand-action time where the predicted verb class matches. ``Task right, hand wrong'': fraction of $S$-true time with at least one hand wrong. ``Same verb'': among $S$-true instants where the reference gives the two hands different verbs, the fraction where the system gives both hands the same verb. 95\% CIs from a cluster bootstrap over source videos ($B=2000$).}
\label{tab:supp_subtask_hand}
\begin{fitwidth}\begin{tabular}{@{}lcccccc@{}}
\toprule
System & $P(S)$ & $P(A)$ & $P(A\,|\,S)$ & $P(A\,|\,S)-P(A)$ & Task right, hand wrong & Same verb \\
\midrule
\multicolumn{7}{@{}l}{\textit{Standalone models}} \\
\quad GPT-6 Astra (1\,fps) & 0.811 & 0.506 & 0.549 & $+0.044$ [0.029, 0.060] & 53\% & 17\% [9, 27] \\
\quad GPT-6 Astra (4\,fps) & 0.834 & 0.522 & 0.557 & $+0.036$ [0.026, 0.046] & 52\% & 14\% [8, 21] \\
\quad Gemini 3.8 Flash (1\,fps) & 0.670 & 0.403 & 0.485 & $+0.082$ [0.057, 0.105] & 63\% & 33\% [23, 42] \\
\quad Gemini 3.8 Flash (4\,fps) & 0.678 & 0.431 & 0.506 & $+0.074$ [0.048, 0.103] & 60\% & 24\% [14, 34] \\
\quad Glimpse (1\,fps) & 0.624 & 0.392 & 0.502 & $+0.110$ [0.083, 0.140] & 55\% & 33\% [19, 47] \\
\quad Glimpse (4\,fps) & 0.719 & 0.428 & 0.492 & $+0.065$ [0.044, 0.086] & 57\% & 32\% [18, 46] \\
\midrule
\multicolumn{7}{@{}l}{\textit{Harnesses}} \\
\quad Argus / GPT-6 Astra & 0.381 & 0.334 & 0.387 & $+0.052$ [0.018, 0.087] & 68\% & 35\% [20, 48] \\
\quad Argus / GPT-6.1 Sol & 0.333 & 0.327 & 0.432 & $+0.105$ [0.055, 0.145] & 64\% & 44\% [27, 58] \\
\quad Perceptron Egocentric 1.0 & 0.830 & 0.433 & 0.465 & $+0.032$ [0.025, 0.042] & 62\% & 15\% [10, 21] \\
\bottomrule
\end{tabular}\end{fitwidth}
\end{table*}

\paragraph{One-to-one F1 at other thresholds (Sec.~5.2)}
\Cref{tab:supp_wgo_f1} repeats the subtask comparison of Fig.~4 of the main paper at temporal IoU thresholds from 0.1 to 0.75, with the same evaluation code, rubric, judge, and predictions; the 0.75 column matches that figure. Lower thresholds raise every score but barely change the ranking (Kendall $\tau\geq0.96$ against the 0.75 ranking), and the reference-label oracle stays below every system. \Cref{tab:supp_f1} applies the same matching to hand actions, whose labels must share a verb class, and \cref{tab:supp_capf1} applies the full pipeline to hand captions; WGO-Bench's rubric was written for subtasks, so the caption results are our adaptation. On captions, GPT-6 Astra at 4\,fps ranks first at every threshold, and the order of the lower-scoring systems is less stable at low thresholds (Kendall $\tau=0.50$ at $k{=}0.1$). On both hand tasks, the oracle again stays below every system at every threshold.

\begin{table*}[t]
\centering\scriptsize
\setlength{\tabcolsep}{3pt}
\caption{\textbf{Subtask semantic and segment F1 at temporal IoU thresholds $k$}, computed exactly as in Fig.~4 of the main paper (WGO-Bench one-to-one matching with outer boundaries snapped, published rubric, Gemini~3.5 Flash judge, same predictions); the $k{=}0.75$ column reproduces Fig.~4. Values are pooled over the 137 clips; semantic F1 shows 95\% CIs from a cluster bootstrap over source videos ($B=10{,}000$). Segment F1 ignores labels and upper-bounds semantic F1. Fig.~4 plots the reported PSD values; the rescoring behind its F1 values gives slightly higher PSD for Gemini~3.8 Flash and Glimpse at 1\,fps (0.645 and 0.594 vs.\ 0.639 and 0.590).}
\label{tab:supp_wgo_f1}
\resizebox{\textwidth}{!}{\begin{tabular}{@{}lcccccccc@{}}
\toprule
& \multicolumn{4}{c}{Semantic F1} & \multicolumn{4}{c}{Segment F1} \\
\cmidrule(lr){2-5}\cmidrule(l){6-9}
System & $k{=}0.1$ & 0.25 & 0.5 & 0.75 & $k{=}0.1$ & 0.25 & 0.5 & 0.75 \\
\midrule
\multicolumn{9}{@{}l}{\textit{Standalone models}} \\
\quad GPT-6 Astra (1\,fps) & 0.548 [0.51, 0.58] & 0.519 [0.48, 0.56] & 0.378 [0.34, 0.42] & 0.173 [0.15, 0.21] & 0.721 & 0.700 & 0.511 & 0.220 \\
\quad GPT-6 Astra (4\,fps) & 0.583 [0.55, 0.61] & 0.556 [0.52, 0.59] & 0.439 [0.41, 0.47] & 0.251 [0.22, 0.29] & 0.751 & 0.736 & 0.587 & 0.314 \\
\quad Gemini 3.8 Flash (1\,fps) & 0.346 [0.31, 0.39] & 0.304 [0.26, 0.35] & 0.188 [0.15, 0.24] & 0.090 [0.06, 0.12] & 0.504 & 0.465 & 0.282 & 0.131 \\
\quad Gemini 3.8 Flash (4\,fps) & 0.371 [0.34, 0.41] & 0.323 [0.29, 0.37] & 0.198 [0.16, 0.25] & 0.096 [0.07, 0.13] & 0.547 & 0.505 & 0.326 & 0.150 \\
\quad Glimpse (1\,fps) & 0.437 [0.39, 0.48] & 0.407 [0.36, 0.45] & 0.260 [0.23, 0.29] & 0.124 [0.10, 0.15] & 0.628 & 0.606 & 0.404 & 0.177 \\
\quad Glimpse (4\,fps) & 0.480 [0.44, 0.52] & 0.444 [0.41, 0.48] & 0.317 [0.28, 0.36] & 0.145 [0.12, 0.17] & 0.687 & 0.669 & 0.476 & 0.210 \\
\midrule
\multicolumn{9}{@{}l}{\textit{Harnesses}} \\
\quad Argus / GPT-6 Astra & 0.273 [0.24, 0.31] & 0.196 [0.17, 0.23] & 0.103 [0.08, 0.13] & 0.039 [0.03, 0.06] & 0.662 & 0.633 & 0.408 & 0.161 \\
\quad Argus / GPT-6.1 Sol & 0.271 [0.25, 0.30] & 0.199 [0.17, 0.23] & 0.109 [0.09, 0.14] & 0.043 [0.03, 0.06] & 0.686 & 0.649 & 0.409 & 0.136 \\
\quad Perceptron Egocentric 1.0 & 0.651 [0.62, 0.69] & 0.620 [0.58, 0.66] & 0.490 [0.45, 0.53] & 0.280 [0.25, 0.32] & 0.827 & 0.814 & 0.653 & 0.348 \\
\midrule
\multicolumn{9}{@{}l}{\textit{Specialist pipeline}} \\
\quad NVIDIA FLORA & 0.458 [0.42, 0.49] & 0.427 [0.39, 0.46] & 0.307 [0.28, 0.33] & 0.144 [0.12, 0.16] & 0.747 & 0.722 & 0.529 & 0.236 \\
\midrule
Reference-label oracle & 0.115 [0.10, 0.14] & 0.048 [0.03, 0.07] & 0.011 [0.01, 0.02] & 0.003 [0.00, 0.01] & 0.118 & 0.048 & 0.011 & 0.003 \\
\bottomrule
\end{tabular}}
\end{table*}
\begin{table*}[t]
\centering\footnotesize
\caption{\textbf{One-to-one F1 for hand actions at temporal IoU thresholds $k$.} Each predicted segment is matched to at most one reference segment on the same hand with IoU ${\geq}k$, and the two labels must share a verb class (clip mean over 137 clips, both hands pooled per clip).}
\label{tab:supp_f1}
{\begin{tabular}{@{}lcccc@{}}
\toprule
System & $k{=}0.1$ & 0.25 & 0.5 & 0.75 \\
\midrule
\multicolumn{5}{@{}l}{\textit{Standalone models}} \\
\quad GPT-6 Astra (1\,fps) & 0.464 & 0.412 & 0.284 & 0.129 \\
\quad GPT-6 Astra (4\,fps) & 0.464 & 0.419 & 0.306 & 0.173 \\
\quad Gemini 3.8 Flash (1\,fps) & 0.381 & 0.324 & 0.200 & 0.091 \\
\quad Gemini 3.8 Flash (4\,fps) & 0.383 & 0.336 & 0.214 & 0.097 \\
\quad Glimpse (1\,fps) & 0.330 & 0.268 & 0.171 & 0.081 \\
\quad Glimpse (4\,fps) & 0.368 & 0.309 & 0.196 & 0.093 \\
\midrule
\multicolumn{5}{@{}l}{\textit{Harnesses}} \\
\quad Argus / GPT-6 Astra & 0.278 & 0.227 & 0.124 & 0.040 \\
\quad Argus / GPT-6.1 Sol & 0.250 & 0.198 & 0.098 & 0.035 \\
\quad Perceptron Egocentric 1.0 & 0.375 & 0.319 & 0.203 & 0.083 \\
\midrule
Reference-label oracle & 0.158 & 0.098 & 0.041 & 0.018 \\
\bottomrule
\end{tabular}}
\end{table*}
\begin{table*}[t]
\centering\scriptsize
\setlength{\tabcolsep}{3pt}
\caption{\textbf{Hand-caption semantic and segment F1 at temporal IoU thresholds $k$}, with the same scorer, rubric, judge, and pooling as \cref{tab:supp_wgo_f1}. WGO-Bench's rubric was written for subtask labels, so applying it to hand captions is our adaptation. Left- and right-hand timelines are matched separately and their counts pooled. FLORA outputs no captions.}
\label{tab:supp_capf1}
\resizebox{\textwidth}{!}{\begin{tabular}{@{}lcccccccc@{}}
\toprule
& \multicolumn{4}{c}{Semantic F1} & \multicolumn{4}{c}{Segment F1} \\
\cmidrule(lr){2-5}\cmidrule(l){6-9}
System & $k{=}0.1$ & 0.25 & 0.5 & 0.75 & $k{=}0.1$ & 0.25 & 0.5 & 0.75 \\
\midrule
\multicolumn{9}{@{}l}{\textit{Standalone models}} \\
\quad GPT-6 Astra (1\,fps) & 0.555 [0.53, 0.58] & 0.516 [0.49, 0.54] & 0.340 [0.31, 0.37] & 0.132 [0.11, 0.16] & 0.748 & 0.719 & 0.481 & 0.177 \\
\quad GPT-6 Astra (4\,fps) & 0.579 [0.56, 0.60] & 0.548 [0.53, 0.56] & 0.405 [0.38, 0.43] & 0.198 [0.18, 0.23] & 0.759 & 0.739 & 0.559 & 0.259 \\
\quad Gemini 3.8 Flash (1\,fps) & 0.396 [0.37, 0.42] & 0.343 [0.32, 0.37] & 0.200 [0.18, 0.23] & 0.079 [0.06, 0.10] & 0.688 & 0.654 & 0.393 & 0.138 \\
\quad Gemini 3.8 Flash (4\,fps) & 0.373 [0.35, 0.40] & 0.332 [0.30, 0.36] & 0.208 [0.18, 0.24] & 0.089 [0.07, 0.11] & 0.686 & 0.654 & 0.427 & 0.170 \\
\quad Glimpse (1\,fps) & 0.380 [0.34, 0.41] & 0.324 [0.29, 0.36] & 0.186 [0.16, 0.21] & 0.081 [0.06, 0.10] & 0.615 & 0.575 & 0.334 & 0.129 \\
\quad Glimpse (4\,fps) & 0.390 [0.36, 0.42] & 0.339 [0.30, 0.38] & 0.209 [0.18, 0.24] & 0.090 [0.07, 0.12] & 0.599 & 0.562 & 0.338 & 0.132 \\
\midrule
\multicolumn{9}{@{}l}{\textit{Harnesses}} \\
\quad Argus / GPT-6 Astra & 0.415 [0.37, 0.44] & 0.362 [0.32, 0.39] & 0.203 [0.17, 0.23] & 0.067 [0.05, 0.08] & 0.584 & 0.541 & 0.320 & 0.103 \\
\quad Argus / GPT-6.1 Sol & 0.378 [0.34, 0.40] & 0.318 [0.28, 0.35] & 0.161 [0.13, 0.18] & 0.048 [0.04, 0.06] & 0.567 & 0.522 & 0.281 & 0.079 \\
\quad Perceptron Egocentric 1.0 & 0.447 [0.41, 0.47] & 0.401 [0.37, 0.43] & 0.276 [0.25, 0.30] & 0.120 [0.10, 0.14] & 0.674 & 0.651 & 0.454 & 0.181 \\
\midrule
Reference-label oracle & 0.075 [0.06, 0.10] & 0.028 [0.02, 0.05] & 0.008 [0.00, 0.02] & 0.003 [0.00, 0.01] & 0.077 & 0.029 & 0.008 & 0.003 \\
\bottomrule
\end{tabular}}
\end{table*}

\paragraph{Boundary F1 (Sec.~5.2)}
\Cref{tab:supp_bf1} evaluates boundary placement alone. Within $\pm0.25$\,s, the best systems reach 0.32 on subtasks and 0.48 on hand actions, well below their PSD, and recover at most 30\% of the subtask boundaries that belong to segments shorter than 1\,s. Moving from 4 to 1\,fps lowers boundary F1 for GPT-6 Astra and Gemini on every task. Systems that over-segment trade precision for recall: Argus predicts about twice as many hand boundaries as the reference.

\begin{table*}[t]
\centering\footnotesize
\setlength{\tabcolsep}{3.5pt}
\caption{\textbf{Boundary F1.} Labels are ignored. Every segment start or end, excluding those within 0.1\,s of the clip's own start or end, is a boundary; a predicted boundary matches a reference boundary within $\pm\delta$ (one-to-one, greedy by distance). BF1 is the clip mean; ``short R'' is the pooled recall at $\delta=0.25$\,s of reference boundaries belonging to segments shorter than 1\,s. The oracle has no internal boundaries and scores 0 by construction.}
\label{tab:supp_bf1}
\begin{fitwidth}\begin{tabular}{@{}lccccccccc@{}}
\toprule
& \multicolumn{3}{c}{Subtask} & \multicolumn{3}{c}{Hand action} & \multicolumn{3}{c}{Hand caption} \\
\cmidrule(lr){2-4}\cmidrule(lr){5-7}\cmidrule(l){8-10}
System & BF1@0.1 & BF1@0.25 & short R & BF1@0.1 & BF1@0.25 & short R & BF1@0.1 & BF1@0.25 & short R \\
\midrule
\multicolumn{10}{@{}l}{\textit{Standalone models}} \\
\quad GPT-6 Astra (1\,fps) & 0.109 & 0.194 & 0.132 & 0.167 & 0.335 & 0.381 & 0.148 & 0.286 & 0.248 \\
\quad GPT-6 Astra (4\,fps) & 0.161 & 0.318 & 0.298 & 0.247 & 0.480 & 0.636 & 0.202 & 0.429 & 0.379 \\
\quad Gemini 3.8 Flash (1\,fps) & 0.055 & 0.131 & 0.093 & 0.115 & 0.273 & 0.236 & 0.110 & 0.243 & 0.207 \\
\quad Gemini 3.8 Flash (4\,fps) & 0.083 & 0.182 & 0.109 & 0.156 & 0.324 & 0.333 & 0.157 & 0.321 & 0.314 \\
\quad Glimpse (1\,fps) & 0.106 & 0.176 & 0.140 & 0.090 & 0.180 & 0.163 & 0.109 & 0.202 & 0.163 \\
\quad Glimpse (4\,fps) & 0.101 & 0.168 & 0.112 & 0.102 & 0.206 & 0.169 & 0.099 & 0.188 & 0.149 \\
\midrule
\multicolumn{10}{@{}l}{\textit{Harnesses}} \\
\quad Argus / GPT-6 Astra & 0.126 & 0.225 & 0.209 & 0.202 & 0.395 & 0.605 & 0.202 & 0.387 & 0.582 \\
\quad Argus / GPT-6.1 Sol & 0.090 & 0.187 & 0.167 & 0.169 & 0.341 & 0.547 & 0.173 & 0.341 & 0.546 \\
\quad Perceptron Egocentric 1.0 & 0.165 & 0.323 & 0.295 & 0.212 & 0.384 & 0.522 & 0.228 & 0.407 & 0.576 \\
\midrule
\multicolumn{10}{@{}l}{\textit{Specialist pipeline}} \\
\quad NVIDIA FLORA & 0.123 & 0.261 & 0.279 & \na & \na & \na & \na & \na & \na \\
\midrule
Reference-label oracle & 0.000 & 0.000 & 0.000 & 0.000 & 0.000 & 0.000 & 0.000 & 0.000 & 0.000 \\
\bottomrule
\end{tabular}\end{fitwidth}
\end{table*}

\paragraph{Short segments (Sec.~5.3)}
\Cref{tab:supp_bins} adds 95\% CIs to the duration-binned scores. Every system scores lower on reference subtasks shorter than 0.5\,s than on those of at least 1\,s; with 24 clips in that bin, the intervals are wide.

\begin{table*}[t]
\centering\scriptsize
\setlength{\tabcolsep}{2.5pt}
\caption{\textbf{Duration-binned PSD with 95\% CIs} (Table~4 of the main paper). Cluster bootstrap over source videos ($B=10{,}000$). The $<$0.5\,s subtask bin contains 24 clips from 18 videos, so its intervals are wide and most differences in that column are not significant.}
\label{tab:supp_bins}
\resizebox{\textwidth}{!}{\begin{tabular}{@{}lccccccccc@{}}
\toprule
& \multicolumn{3}{c}{Subtask} & \multicolumn{3}{c}{Hand action} & \multicolumn{3}{c}{Hand caption} \\
\cmidrule(lr){2-4}\cmidrule(lr){5-7}\cmidrule(l){8-10}
System & $<$0.5\,s & 0.5--1\,s & ${\geq}$1\,s & $<$0.5\,s & 0.5--1\,s & ${\geq}$1\,s & $<$0.5\,s & 0.5--1\,s & ${\geq}$1\,s \\
\midrule
\multicolumn{10}{@{}l}{\textit{Standalone models}} \\
\quad GPT-6 Astra (1\,fps) & 0.595 [0.40, 0.78] & 0.500 [0.40, 0.59] & 0.807 [0.78, 0.84] & 0.341 [0.26, 0.43] & 0.355 [0.30, 0.40] & 0.520 [0.45, 0.60] & 0.415 [0.35, 0.49] & 0.575 [0.51, 0.63] & 0.800 [0.77, 0.83] \\
\quad GPT-6 Astra (4\,fps) & 0.503 [0.29, 0.70] & 0.649 [0.56, 0.73] & 0.831 [0.81, 0.86] & 0.422 [0.34, 0.53] & 0.415 [0.37, 0.46] & 0.531 [0.46, 0.62] & 0.560 [0.49, 0.63] & 0.642 [0.58, 0.69] & 0.830 [0.81, 0.86] \\
\quad Gemini 3.8 Flash (1\,fps) & 0.361 [0.17, 0.60] & 0.320 [0.22, 0.44] & 0.670 [0.63, 0.72] & 0.191 [0.13, 0.26] & 0.252 [0.21, 0.30] & 0.436 [0.38, 0.51] & 0.295 [0.22, 0.37] & 0.383 [0.34, 0.42] & 0.619 [0.59, 0.66] \\
\quad Gemini 3.8 Flash (4\,fps) & 0.375 [0.17, 0.58] & 0.392 [0.30, 0.50] & 0.695 [0.66, 0.74] & 0.206 [0.13, 0.28] & 0.273 [0.23, 0.32] & 0.435 [0.38, 0.50] & 0.343 [0.29, 0.41] & 0.379 [0.32, 0.44] & 0.618 [0.57, 0.68] \\
\quad Glimpse (1\,fps) & 0.328 [0.14, 0.53] & 0.279 [0.19, 0.37] & 0.616 [0.57, 0.66] & 0.212 [0.14, 0.27] & 0.185 [0.13, 0.24] & 0.392 [0.33, 0.46] & 0.264 [0.18, 0.34] & 0.337 [0.27, 0.39] & 0.631 [0.58, 0.68] \\
\quad Glimpse (4\,fps) & 0.380 [0.20, 0.59] & 0.410 [0.32, 0.52] & 0.720 [0.68, 0.76] & 0.193 [0.13, 0.26] & 0.212 [0.16, 0.26] & 0.433 [0.38, 0.50] & 0.281 [0.20, 0.37] & 0.351 [0.27, 0.43] & 0.625 [0.56, 0.69] \\
\midrule
\multicolumn{10}{@{}l}{\textit{Harnesses}} \\
\quad Argus / GPT-6 Astra & 0.135 [0.01, 0.28] & 0.133 [0.07, 0.20] & 0.381 [0.33, 0.45] & 0.321 [0.25, 0.39] & 0.268 [0.22, 0.31] & 0.358 [0.31, 0.42] & 0.414 [0.34, 0.50] & 0.490 [0.42, 0.55] & 0.647 [0.61, 0.68] \\
\quad Argus / GPT-6.1 Sol & 0.098 [0.00, 0.21] & 0.106 [0.06, 0.16] & 0.332 [0.27, 0.40] & 0.262 [0.19, 0.35] & 0.205 [0.17, 0.24] & 0.355 [0.30, 0.42] & 0.433 [0.35, 0.52] & 0.441 [0.37, 0.50] & 0.648 [0.61, 0.69] \\
\quad Perceptron Egocentric 1.0 & 0.559 [0.38, 0.72] & 0.615 [0.52, 0.72] & 0.814 [0.79, 0.84] & 0.298 [0.23, 0.37] & 0.286 [0.25, 0.33] & 0.461 [0.41, 0.53] & 0.447 [0.33, 0.54] & 0.446 [0.38, 0.50] & 0.678 [0.65, 0.71] \\
\midrule
\multicolumn{10}{@{}l}{\textit{Specialist pipeline}} \\
\quad NVIDIA FLORA & 0.579 [0.38, 0.77] & 0.615 [0.51, 0.72] & 0.777 [0.73, 0.81] & \na & \na & \na & \na & \na & \na \\
\bottomrule
\end{tabular}}
\end{table*}

\begin{figure*}[t]
\centering\includegraphics[width=\textwidth]{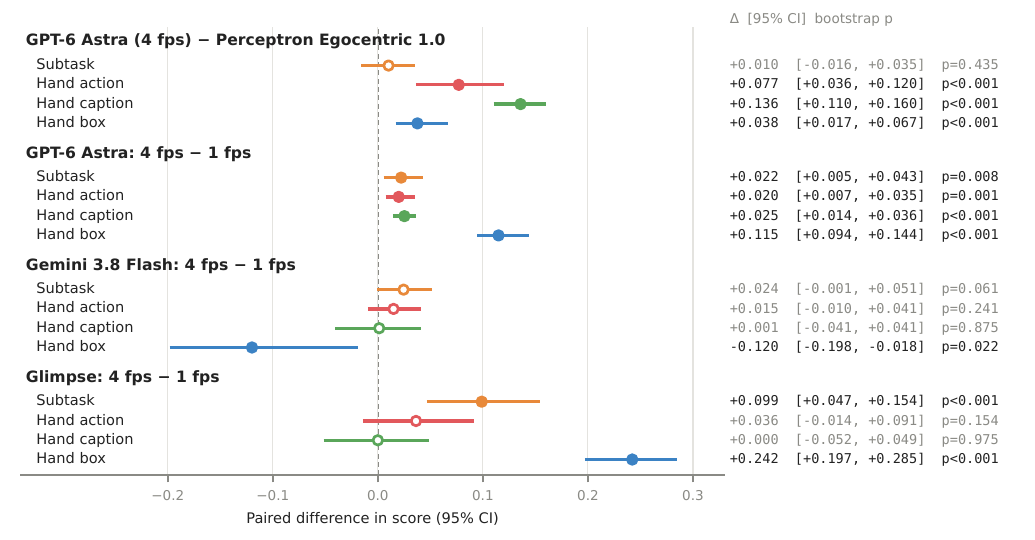}
\caption{\textbf{GPT-6 Astra ties Perceptron Egocentric on subtasks but leads on all three hand tasks, and a higher frame rate mostly helps.} GPT-6 Astra (4\,fps) minus Perceptron is $+0.010$ on subtasks (CI includes zero) and $+0.04$ to $+0.14$ on hand actions, captions, and boxes. Moving from 1 to 4\,fps improves GPT-6 Astra on every task and Glimpse on subtasks and boxes, while Gemini's boxes get worse ($-0.120$). Paired differences with 95\% CIs: each row is the difference in score between two configurations on one task, using the same resampled source videos for both (cluster bootstrap, $B=10{,}000$). Frame-rate rows show 4\,fps $-$ 1\,fps, so positive values mean the higher frame rate scores better. Filled markers: the CI excludes zero; hollow markers: it does not. Values at right give the difference, its CI, and the two-sided bootstrap $p$-value.}
\label{fig:supp_paired}
\end{figure*}

\paragraph{Paired comparisons and frame rate (Secs.~5.1, 5.4)}
\Cref{fig:supp_paired} tests the differences cited in the main paper: GPT-6 Astra against Perceptron Egocentric~1.0, and each frame-rate pair.

\paragraph{Hand boxes under IoU (Sec.~4.2)}
CHF counts a hit when the predicted box's center falls inside the reference box, so a very large box could in principle score well. \Cref{tab:supp_iou} shows that it does not: predicted boxes are typically reference-sized or smaller (median area ratio 0.44--0.98), and under 0.25\% of hits come from boxes over four times the reference area. CHF and mean IoU rank systems similarly (Kendall $\tau=0.81$); CHF is lenient mainly toward small or offset boxes (over half of Glimpse's hits have IoU ${<}0.3$). The largest ranking change is at the top: GPT-6 Astra at 4\,fps leads on CHF, while Perceptron Egocentric~1.0 leads on mIoU (0.812 vs.\ 0.618).

\begin{table*}[t]
\centering\footnotesize
\caption{\textbf{Hand boxes under CHF and standard IoU metrics}, on the same predictions as the reported CHF (mean over 137 clips). mIoU: mean IoU over reference boxes (0 where no box is predicted), with 95\% CIs from a cluster bootstrap over source videos ($B=10{,}000$). R@$t$: fraction of reference boxes matched with IoU ${\geq}t$. Low-IoU hits: \% of CHF hits with IoU ${<}0.3$. Area ratio: median predicted-to-reference box area over CHF hits. VLM boxes are predicted at 1--4\,fps and interpolated to 30\,fps, so R@0.75 is strict for them; mIoU and R@0.5 are the fairer summaries. Argus and FLORA output no boxes. Best in bold, second underlined.}
\label{tab:supp_iou}
\begin{fitwidth}\begin{tabular}{@{}lcccccc@{}}
\toprule
System & CHF$\uparrow$ & mIoU$\uparrow$ & R@0.5$\uparrow$ & R@0.75$\uparrow$ & Low-IoU hits (\%)$\downarrow$ & Area ratio \\
\midrule
\multicolumn{7}{@{}l}{\textit{Standalone models}} \\
\quad GPT-6 Astra (1\,fps) & 0.865 & 0.479 [0.45, 0.50] & 0.521 & 0.095 & 9.4 & 0.70 \\
\quad GPT-6 Astra (4\,fps) & \textbf{0.979} & \underline{0.618} [0.59, 0.64] & \underline{0.811} & \underline{0.196} & \underline{2.3} & 0.70 \\
\quad Gemini 3.8 Flash (1\,fps) & 0.574 & 0.314 [0.27, 0.35] & 0.298 & 0.049 & 14.9 & 0.73 \\
\quad Gemini 3.8 Flash (4\,fps) & 0.454 & 0.266 [0.23, 0.31] & 0.290 & 0.059 & 9.3 & 0.69 \\
\quad Glimpse (1\,fps) & 0.247 & 0.091 [0.07, 0.11] & 0.026 & 0.001 & 53.9 & 0.44 \\
\quad Glimpse (4\,fps) & 0.489 & 0.180 [0.16, 0.20] & 0.058 & 0.002 & 51.6 & 0.46 \\
\midrule
\multicolumn{7}{@{}l}{\textit{Harnesses}} \\
\quad Perceptron Egocentric 1.0 & \underline{0.942} & \textbf{0.812} [0.77, 0.84] & \textbf{0.917} & \textbf{0.770} & \textbf{0.6} & 0.98 \\
\bottomrule
\end{tabular}\end{fitwidth}
\end{table*}

\paragraph{By chore and by hand}
\Cref{tab:supp_perchore} breaks the results down by chore group. Hand actions vary most: eight of nine systems score lowest on folding and arranging cloth (GPT-6 Astra at 4\,fps: 0.325, 95\% CI $[0.29, 0.37]$, vs.\ 0.639 $[0.54, 0.73]$ on washing and wiping). Subtasks are hardest on picking up and placing objects on average. System rankings are mostly stable across groups (Kendall $\tau$ with the overall hand-action ranking 0.67--1.00). \Cref{tab:supp_lr} compares the two hands: single-model systems show no left--right difference on hand actions, while both Argus configurations score lower on the left hand.

\begin{table*}[t]
\centering\footnotesize
\caption{\textbf{PSD by chore group} (groups as in \cref{tab:supp_chores}; mean over the clips in each group). Source videos per group: Cloth 12 / Wash/wipe 20 / Pick/place 8 / Sweep/mop 6. $^\dagger$Low $n$: 6 videos and 17 clips, so its CIs are wide. Each video shows one chore, so group differences can also reflect differences between recordings.}
\label{tab:supp_perchore}
\begin{fitwidth}\begin{tabular}{@{}lcccccccc@{}}
\toprule
& \multicolumn{4}{c}{Subtask} & \multicolumn{4}{c}{Hand action} \\
\cmidrule(lr){2-5}\cmidrule(l){6-9}
System & Cloth & Wash/wipe & Pick/place & Sweep/mop$^\dagger$ & Cloth & Wash/wipe & Pick/place & Sweep/mop$^\dagger$ \\
\midrule
\multicolumn{9}{@{}l}{\textit{Standalone models}} \\
\quad GPT-6 Astra (1\,fps) & 0.770 & 0.799 & 0.683 & 0.868 & 0.333 & 0.603 & 0.473 & 0.648 \\
\quad GPT-6 Astra (4\,fps) & 0.785 & 0.838 & 0.710 & 0.865 & 0.325 & 0.639 & 0.520 & 0.679 \\
\quad Gemini 3.8 Flash (1\,fps) & 0.553 & 0.723 & 0.623 & 0.732 & 0.265 & 0.494 & 0.391 & 0.534 \\
\quad Gemini 3.8 Flash (4\,fps) & 0.605 & 0.753 & 0.619 & 0.696 & 0.285 & 0.511 & 0.377 & 0.570 \\
\quad Glimpse (1\,fps) & 0.582 & 0.579 & 0.531 & 0.728 & 0.278 & 0.420 & 0.285 & 0.534 \\
\quad Glimpse (4\,fps) & 0.684 & 0.662 & 0.657 & 0.817 & 0.311 & 0.487 & 0.332 & 0.490 \\
\midrule
\multicolumn{9}{@{}l}{\textit{Harnesses}} \\
\quad Argus / GPT-6 Astra & 0.263 & 0.494 & 0.282 & 0.514 & 0.264 & 0.418 & 0.254 & 0.484 \\
\quad Argus / GPT-6.1 Sol & 0.223 & 0.397 & 0.214 & 0.557 & 0.243 & 0.418 & 0.275 & 0.457 \\
\quad Perceptron Egocentric 1.0 & 0.787 & 0.802 & 0.727 & 0.837 & 0.303 & 0.565 & 0.405 & 0.477 \\
\midrule
\multicolumn{9}{@{}l}{\textit{Specialist pipeline}} \\
\quad NVIDIA FLORA & 0.784 & 0.773 & 0.607 & 0.772 & \na & \na & \na & \na \\
\midrule
Mean over systems & 0.604 & 0.682 & 0.565 & 0.739 & 0.289 & 0.506 & 0.368 & 0.541 \\
\bottomrule
\end{tabular}\end{fitwidth}
\end{table*}
\begin{table}[!htb]
\centering\scriptsize
\setlength{\tabcolsep}{3pt}
\caption{\textbf{Left minus right hand}, paired per clip (hand-action PSD and hand-box CHF; 95\% CIs from a cluster bootstrap over source videos, $B=10{,}000$). Bold: CI excludes zero.}
\label{tab:supp_lr}
\colfit{\begin{tabular}{@{}lcc@{}}
\toprule
System & Hand action & Hand box \\
\midrule
\multicolumn{3}{@{}l}{\textit{Standalone models}} \\
\quad GPT-6 Astra (1\,fps) & $-0.001$ $[-0.04, +0.04]$ & $\mathbf{+0.056}$ $[+0.04, +0.08]$ \\
\quad GPT-6 Astra (4\,fps) & $-0.004$ $[-0.05, +0.03]$ & $+0.007$ $[-0.00, +0.02]$ \\
\quad Gemini 3.8 Flash (1\,fps) & $-0.005$ $[-0.04, +0.04]$ & $\mathbf{+0.060}$ $[+0.03, +0.09]$ \\
\quad Gemini 3.8 Flash (4\,fps) & $-0.010$ $[-0.06, +0.03]$ & $\mathbf{+0.057}$ $[+0.02, +0.10]$ \\
\quad Glimpse (1\,fps) & $-0.027$ $[-0.06, +0.01]$ & $-0.014$ $[-0.04, +0.02]$ \\
\quad Glimpse (4\,fps) & $+0.003$ $[-0.03, +0.04]$ & $-0.011$ $[-0.04, +0.02]$ \\
\midrule
\multicolumn{3}{@{}l}{\textit{Harnesses}} \\
\quad Argus / GPT-6 Astra & $\mathbf{-0.080}$ $[-0.13, -0.04]$ & \na \\
\quad Argus / GPT-6.1 Sol & $\mathbf{-0.053}$ $[-0.10, -0.02]$ & \na \\
\quad Perceptron Egocentric 1.0 & $+0.002$ $[-0.04, +0.05]$ & $-0.002$ $[-0.03, +0.02]$ \\
\bottomrule
\end{tabular}}
\end{table}

{\small
\begin{thebibliography}{22}
\providecommand{\natexlab}[1]{#1}
\providecommand{\url}[1]{\texttt{#1}}
\expandafter\ifx\csname urlstyle\endcsname\relax
  \providecommand{\doi}[1]{doi: #1}\else
  \providecommand{\doi}{doi: \begingroup \urlstyle{rm}\Url}\fi

\bibitem[Kareer et~al.(2025)Kareer, Patel, Punamiya, Mathur, Cheng, Wang,
  Hoffman, and Xu]{kareer2024egomimic}
Simar Kareer, Dhruv Patel, Ryan Punamiya, Pranay Mathur, Shuo Cheng, Chen Wang,
  Judy Hoffman, and Danfei Xu.
\newblock {EgoMimic: Scaling Imitation Learning via Egocentric Video}.
\newblock In \emph{2025 IEEE International Conference on Robotics and
  Automation (ICRA)}, pages 13226--13233, 2025.
\newblock \doi{10.1109/ICRA55743.2025.11127989}.

\bibitem[Zheng et~al.(2026)Zheng, Niu, Xie, Wang, Xu, Jiang, Castañeda, Hu,
  Tan, Fu, Darrell, Huang, Zhu, Xu, and Fan]{zheng2026egoscale}
Ruijie Zheng, Dantong Niu, Yuqi Xie, Jing Wang, Mengda Xu, Yunfan Jiang,
  Fernando Castañeda, Fengyuan Hu, You~Liang Tan, Letian Fu, Trevor Darrell,
  Furong Huang, Yuke Zhu, Danfei Xu, and Linxi Fan.
\newblock {EgoScale: Scaling Dexterous Manipulation with Diverse Egocentric
  Human Data}, 2026.
\newblock URL \url{https://arxiv.org/abs/2602.16710}.

\bibitem[Shen et~al.(2026)Shen, Song, Li, Yang, and
  Liu]{shen2026egoactionbench}
Yujiao Shen, Jiahe Song, Haitian Li, Jingkang Yang, and Ziwei Liu.
\newblock {EgoActionBench: Benchmarking Dense Action Captioning for Egocentric
  Human Videos}, 2026.
\newblock URL \url{https://arxiv.org/abs/2611.03646}.

\bibitem[Perrett et~al.(2025)Perrett, Darkhalil, Sinha, Emara, Pollard, Parida,
  Liu, Gatti, Bansal, Flanagan, Chalk, Zhu, Guerrier, Abdelazim, Zhu,
  Moltisanti, Wray, Doughty, and Damen]{perrett2025hdepic}
Toby Perrett, Ahmad Darkhalil, Saptarshi Sinha, Omar Emara, Sam Pollard,
  Kranti~Kumar Parida, Kaiting Liu, Prajwal Gatti, Siddhant Bansal, Kevin
  Flanagan, Jacob Chalk, Zhifan Zhu, Rhodri Guerrier, Fahd Abdelazim, Bin Zhu,
  Davide Moltisanti, Michael Wray, Hazel Doughty, and Dima Damen.
\newblock {HD-EPIC: A Highly-Detailed Egocentric Video Dataset}.
\newblock In \emph{2025 IEEE/CVF Conference on Computer Vision and Pattern
  Recognition (CVPR)}, pages 23901--23913, 2025.
\newblock \doi{10.1109/CVPR52734.2025.02226}.

\bibitem[Grauman et~al.(2022)Grauman, Westbury, Byrne, Chavis, Furnari,
  Girdhar, Hamburger, Jiang, Liu, Liu, Martin, Nagarajan, Radosavovic,
  Ramakrishnan, Ryan, Sharma, Wray, Xu, Xu, Zhao, Bansal, Batra, Cartillier,
  Crane, Do, Doulaty, Erapalli, Feichtenhofer, Fragomeni, Fu, Gebreselasie,
  González, Hillis, Huang, Huang, Jia, Khoo, Kol{\'a}{\v{r}}, Kottur, Kumar,
  Landini, Li, Li, Li, Mangalam, Modhugu, Munro, Murrell, Nishiyasu, Price,
  Puentes, Ramazanova, Sari, Somasundaram, Southerland, Sugano, Tao, Vo, Wang,
  Wu, Yagi, Zhao, Zhu, Arbeláez, Crandall, Damen, Farinella, Fuegen, Ghanem,
  Ithapu, Jawahar, Joo, Kitani, Li, Newcombe, Oliva, Park, Rehg, Sato, Shi,
  Shou, Torralba, Torresani, Yan, and Malik]{grauman2022ego4d}
Kristen Grauman, Andrew Westbury, Eugene Byrne, Zachary Chavis, Antonino
  Furnari, Rohit Girdhar, Jackson Hamburger, Hao Jiang, Miao Liu, Xingyu Liu,
  Miguel Martin, Tushar Nagarajan, Ilija Radosavovic, Santhosh~Kumar
  Ramakrishnan, Fiona Ryan, Jayant Sharma, Michael Wray, Mengmeng Xu,
  Eric~Zhongcong Xu, Chen Zhao, Siddhant Bansal, Dhruv Batra, Vincent
  Cartillier, Sean Crane, Tien Do, Morrie Doulaty, Akshay Erapalli, Christoph
  Feichtenhofer, Adriano Fragomeni, Qichen Fu, Abrham Gebreselasie, Cristina
  González, James Hillis, Xuhua Huang, Yifei Huang, Wenqi Jia, Weslie Khoo,
  J{\'a}chym Kol{\'a}{\v{r}}, Satwik Kottur, Anurag Kumar, Federico Landini,
  Chao Li, Yanghao Li, Zhenqiang Li, Karttikeya Mangalam, Raghava Modhugu,
  Jonathan Munro, Tullie Murrell, Takumi Nishiyasu, Will Price, Paola~Ruiz
  Puentes, Merey Ramazanova, Leda Sari, Kiran Somasundaram, Audrey Southerland,
  Yusuke Sugano, Ruijie Tao, Minh Vo, Yuchen Wang, Xindi Wu, Takuma Yagi, Ziwei
  Zhao, Yunyi Zhu, Pablo Arbeláez, David Crandall, Dima Damen, Giovanni~Maria
  Farinella, Christian Fuegen, Bernard Ghanem, Vamsi~Krishna Ithapu, C.~V.
  Jawahar, Hanbyul Joo, Kris Kitani, Haizhou Li, Richard Newcombe, Aude Oliva,
  Hyun~Soo Park, James~M. Rehg, Yoichi Sato, Jianbo Shi, Mike~Zheng Shou,
  Antonio Torralba, Lorenzo Torresani, Mingfei Yan, and Jitendra Malik.
\newblock {Ego4D: Around the World in 3,000 Hours of Egocentric Video}.
\newblock In \emph{2022 IEEE/CVF Conference on Computer Vision and Pattern
  Recognition (CVPR)}, pages 18973--18990, 2022.
\newblock \doi{10.1109/CVPR52688.2022.01842}.

\bibitem[{Macrodata Labs}(2026)]{macrodata2026}
{Macrodata Labs}.
\newblock {Segmenting Robot Video into Actionable Subtasks}.
\newblock \url{https://macrodata.co/blog/annotating-robot-video-subtasks},
  2026.

\bibitem[Damen et~al.(2022)Damen, Doughty, Farinella, Furnari, Kazakos, Ma,
  Moltisanti, Munro, Perrett, Price, and Wray]{damen2022epic100}
Dima Damen, Hazel Doughty, Giovanni~Maria Farinella, Antonino Furnari,
  Evangelos Kazakos, Jian Ma, Davide Moltisanti, Jonathan Munro, Toby Perrett,
  Will Price, and Michael Wray.
\newblock {Rescaling Egocentric Vision: Collection, Pipeline and Challenges for
  EPIC-KITCHENS-100}.
\newblock \emph{International Journal of Computer Vision}, 130:\penalty0
  33--55, 2022.

\bibitem[Grauman et~al.(2024)Grauman, Westbury, Torresani, Kitani, Malik,
  Afouras, Ashutosh, Baiyya, Bansal, Boote, Byrne, Chavis, Chen, Cheng, Chu,
  Crane, Dasgupta, Dong, Escobar, Forigua, Gebreselasie, Haresh, Huang, Islam,
  Jain, Khirodkar, Kukreja, Liang, Liu, Majumder, Mao, Martin, Mavroudi,
  Nagarajan, Ragusa, Ramakrishnan, Seminara, Somayazulu, Song, Su, Xue, Zhang,
  Zhang, Castillo, Chen, Fu, Furuta, Gonzalez, Gupta, Hu, Huang, Huang, Khoo,
  Kumar, Kuo, Lakhavani, Liu, Luo, Luo, Meredith, Miller, Oguntola, Pan, Peng,
  Pramanick, Ramazanova, Ryan, Shan, Somasundaram, Song, Southerland, Tateno,
  Wang, Wang, Yagi, Yan, Yang, Yu, Zha, Zhao, Zhao, Zhu, Zhuo, Arbelaez,
  Bertasius, Crandall, Damen, Engel, Farinella, Furnari, Ghanem, Hoffman,
  Jawahar, Newcombe, Park, Rehg, Sato, Savva, Shi, Shou, and
  Wray]{grauman2024egoexo4d}
Kristen Grauman, Andrew Westbury, Lorenzo Torresani, Kris Kitani, Jitendra
  Malik, Triantafyllos Afouras, Kumar Ashutosh, Vijay Baiyya, Siddhant Bansal,
  Bikram Boote, Eugene Byrne, Zach Chavis, Joya Chen, Feng Cheng, Fu-Jen Chu,
  Sean Crane, Avijit Dasgupta, Jing Dong, Maria Escobar, Cristhian Forigua,
  Abrham Gebreselasie, Sanjay Haresh, Jing Huang, Md~Mohaiminul Islam, Suyog
  Jain, Rawal Khirodkar, Devansh Kukreja, Kevin~J Liang, Jia-Wei Liu, Sagnik
  Majumder, Yongsen Mao, Miguel Martin, Effrosyni Mavroudi, Tushar Nagarajan,
  Francesco Ragusa, Santhosh~Kumar Ramakrishnan, Luigi Seminara, Arjun
  Somayazulu, Yale Song, Shan Su, Zihui Xue, Edward Zhang, Jinxu Zhang, Angela
  Castillo, Changan Chen, Xinzhu Fu, Ryosuke Furuta, Cristina Gonzalez, Prince
  Gupta, Jiabo Hu, Yifei Huang, Yiming Huang, Weslie Khoo, Anush Kumar, Robert
  Kuo, Sach Lakhavani, Miao Liu, Mi~Luo, Zhengyi Luo, Brighid Meredith, Austin
  Miller, Oluwatumininu Oguntola, Xiaqing Pan, Penny Peng, Shraman Pramanick,
  Merey Ramazanova, Fiona Ryan, Wei Shan, Kiran Somasundaram, Chenan Song,
  Audrey Southerland, Masatoshi Tateno, Huiyu Wang, Yuchen Wang, Takuma Yagi,
  Mingfei Yan, Xitong Yang, Zecheng Yu, Shengxin~Cindy Zha, Chen Zhao, Ziwei
  Zhao, Zhifan Zhu, Jeff Zhuo, Pablo Arbelaez, Gedas Bertasius, David Crandall,
  Dima Damen, Jakob Engel, Giovanni~Maria Farinella, Antonino Furnari, Bernard
  Ghanem, Judy Hoffman, C.~V. Jawahar, Richard Newcombe, Hyun~Soo Park,
  James~M. Rehg, Yoichi Sato, Manolis Savva, Jianbo Shi, Mike~Zheng Shou, and
  Michael Wray.
\newblock {Ego-Exo4D: Understanding Skilled Human Activity from First- and
  Third-Person Perspectives}.
\newblock In \emph{Proceedings of the IEEE/CVF Conference on Computer Vision
  and Pattern Recognition (CVPR)}, 2024.

\bibitem[Darkhalil et~al.(2022)Darkhalil, Shan, Zhu, Ma, Kar, Higgins, Fidler,
  Fouhey, and Damen]{darkhalil2022visor}
Ahmad Darkhalil, Dandan Shan, Bin Zhu, Jian Ma, Amlan Kar, Richard Ely~Locke
  Higgins, Sanja Fidler, David Fouhey, and Dima Damen.
\newblock {{EPIC}-{KITCHENS} {VISOR} Benchmark: {VI}deo Segmentations and
  Object Relations}.
\newblock In \emph{Thirty-sixth Conference on Neural Information Processing
  Systems Datasets and Benchmarks Track}, 2022.
\newblock URL \url{https://openreview.net/forum?id=djnKHOjpb7I}.

\bibitem[Liu et~al.(2022)Liu, Liu, Jiang, Lyu, Wan, Shen, Liang, Fu, Wang, and
  Yi]{liu2022hoi4d}
Yunze Liu, Yun Liu, Che Jiang, Kangbo Lyu, Weikang Wan, Hao Shen, Boqiang
  Liang, Zhoujie Fu, He~Wang, and Li~Yi.
\newblock {HOI4D: A 4D Egocentric Dataset for Category-Level Human-Object
  Interaction}.
\newblock In \emph{2022 IEEE/CVF Conference on Computer Vision and Pattern
  Recognition (CVPR)}, pages 20981--20990, 2022.
\newblock \doi{10.1109/CVPR52688.2022.02034}.

\bibitem[Lepert et~al.(2025)Lepert, Fang, and Bohg]{lepert2025phantom}
Marion Lepert, Jiaying Fang, and Jeannette Bohg.
\newblock {Phantom: Training Robots Without Robots Using Only Human Videos}.
\newblock arXiv:2503.00779, 2025.
\newblock URL \url{https://arxiv.org/abs/2503.00779}.

\bibitem[Yang et~al.(2023)Yang, Nagrani, Seo, Miech, Pont-Tuset, Laptev, Sivic,
  and Schmid]{yang2023vid2seq}
Antoine Yang, Arsha Nagrani, Paul~Hongsuck Seo, Antoine Miech, Jordi
  Pont-Tuset, Ivan Laptev, Josef Sivic, and Cordelia Schmid.
\newblock {Vid2Seq: Large-Scale Pretraining of a Visual Language Model for
  Dense Video Captioning}.
\newblock In \emph{2023 IEEE/CVF Conference on Computer Vision and Pattern
  Recognition (CVPR)}, pages 10714--10726, 2023.
\newblock \doi{10.1109/CVPR52729.2023.01032}.

\bibitem[Fujita et~al.(2020)Fujita, Hirao, Kamigaito, Okumura, and
  Nagata]{fujita2020soda}
Soichiro Fujita, Tsutomu Hirao, Hidetaka Kamigaito, Manabu Okumura, and Masaaki
  Nagata.
\newblock {{SODA}: Story Oriented Dense Video Captioning Evaluation Framework}.
\newblock In \emph{ECCV}, 2020.
\newblock URL
  \url{https://www.ecva.net/papers/eccv_2020/papers_ECCV/html/6406_ECCV_2020_paper.php}.

\bibitem[Yao et~al.(2026)Yao, Wei, Zhang, Li, Chen, Song, Wang, Ouyang, Liu,
  Kong, Liu, Wan, Gai, Zhang, and Sun]{yao2026timechat}
Linli Yao, Yuancheng Wei, Yaojie Zhang, Lei Li, Xinlong Chen, Feifan Song,
  Ziyue Wang, Kun Ouyang, Yuanxin Liu, Lingpeng Kong, Qi~Liu, Pengfei Wan, Kun
  Gai, Yuanxing Zhang, and Xu~Sun.
\newblock {TimeChat-Captioner: Scripting Multi-Scene Videos with Time-Aware and
  Structural Audio-Visual Captions}.
\newblock In \emph{Forty-third International Conference on Machine Learning},
  2026.
\newblock URL \url{https://openreview.net/forum?id=TL787dxmIM}.

\bibitem[Wang et~al.(2023)Wang, Kwon, Rad, Pan, Chakraborty, Andrist, Bohus,
  Feniello, Tekin, Frujeri, Joshi, and Pollefeys]{wang2023holoassist}
Xin Wang, Taein Kwon, Mahdi Rad, Bowen Pan, Ishani Chakraborty, Sean Andrist,
  Dan Bohus, Ashley Feniello, Bugra Tekin, Felipe~Vieira Frujeri, Neel Joshi,
  and Marc Pollefeys.
\newblock {HoloAssist: an Egocentric Human Interaction Dataset for Interactive
  AI Assistants in the Real World}.
\newblock In \emph{Proceedings of the IEEE/CVF International Conference on
  Computer Vision (ICCV)}, pages 20270--20281, October 2023.

\bibitem[Lea et~al.(2017)Lea, Flynn, Vidal, Reiter, and Hager]{lea2017temporal}
Colin Lea, Michael~D. Flynn, Ren{\'e} Vidal, Austin Reiter, and Gregory~D.
  Hager.
\newblock Temporal convolutional networks for action segmentation and
  detection.
\newblock In \emph{Proceedings of the IEEE Conference on Computer Vision and
  Pattern Recognition (CVPR)}, pages 156--165, 2017.
\newblock \doi{10.1109/CVPR.2017.113}.

\bibitem[{Perceptron}(2026)]{perceptron2026egocentric}
{Perceptron}.
\newblock {Perceptron Egocentric 1.0}.
\newblock
  \url{https://www.perceptron.inc/blog/introducing-perceptron-egocentric-1-0},
  2026.

\bibitem[{OpenAI}(2026)]{openai2026gpt6astra}
{OpenAI}.
\newblock {GPT-6 Astra: A New Generation of Intelligence}.
\newblock \url{https://openai.com/index/gpt-6-astra/}, 2026.

\bibitem[Leng et~al.(2026)Leng, Man, Li, Wang, Zhang, Punamiya, Patki, Zheng,
  Cao, Yu, Liu, Xu, Levin, Kautz, Zhu, Bjorck, and
  Fan]{leng2026floraopenmodelsuite}
Sicong Leng, Yunze Man, Zhiqi Li, Jing Wang, Yuhe Zhang, Ryan Punamiya,
  Siddharth Patki, Kaiyuan Zheng, {Zi-ang} Cao, Zhiding Yu, Sifei Liu, Danfei
  Xu, Ben Levin, Jan Kautz, Yuke Zhu, Johan Bjorck, and Linxi~"Jim" Fan.
\newblock {FLORA: An Open Model Suite for Scaling Robotics Data Engines}, 2026.
\newblock URL \url{https://arxiv.org/abs/2610.31779}.

\bibitem[{Elorian}(2026)]{elorian2026glimpse}
{Elorian}.
\newblock {Introducing Glimpse: Visual Thinking That Stays Grounded}.
\newblock \url{https://elorian.ai/blog/introducing-glimpse}, October 2026.
\newblock Published October 16, 2026.

\bibitem[{Google DeepMind}(2026)]{google2026gemini38flash}
{Google DeepMind}.
\newblock {Gemini 3.8 Flash}.
\newblock \url{https://deepmind.google/models/model-cards/gemini-3-8-flash/},
  September 2026.
\newblock Model Card.

\bibitem[Li(2026)]{li2026data2}
Eric Li.
\newblock {Argus: A Dense Annotator for Robotics Data}.
\newblock \emph{Pantheon Research}, October 2026.

\end{thebibliography}
}
\end{document}